\documentclass[conference]{IEEEtran}
\IEEEoverridecommandlockouts

\usepackage{booktabs}
\usepackage{graphicx}
\graphicspath{{figures/}}
\usepackage[caption=false,font=footnotesize]{subfig}
\usepackage{amsmath}
\usepackage{amsthm}
\usepackage{mathtools}
\usepackage{bm}

\usepackage{amssymb}
\usepackage{xspace}
\usepackage{pifont}
\usepackage{threeparttable}

\usepackage{balance}

\makeatletter
\newcommand{\tpnw}[1]{\def\TPT@hsize{\hsize#1\relax\@parboxrestore}}
\makeatother
\usepackage{multirow}
\usepackage{enumitem}
\usepackage{algorithm}
\usepackage{algpseudocode}
\usepackage[table]{xcolor}

\usepackage[most]{tcolorbox}
\definecolor{takeawayblue}{RGB}{222,244,248}
\definecolor{takeawayborder}{RGB}{78,132,150}

\theoremstyle{plain}
\newtheorem{theorem}{Theorem}
\newtheorem{proposition}{Proposition}
\newtheorem{lemma}{Lemma}
\newtheorem{corollary}{Corollary}
\theoremstyle{definition}
\newtheorem{definition}{Definition}
\theoremstyle{remark}
\newtheorem{remark}{Remark}
\usepackage{bbding}

\usepackage{tikz}
\usetikzlibrary{arrows.meta,positioning,fit,calc,shapes.geometric}

\usepackage{multicol}
\usepackage{multirow}
\usepackage{makecell}

\usepackage{hyperref}
\usepackage[nameinlink,capitalize]{cleveref}
\usepackage[numbers,sort&compress]{natbib}

\usepackage{bm}
\usepackage{xcolor}

\newcommand{\sys}{\textsc{Cisu}\xspace}        %
\newcommand{\sysfull}{Controlled-Invariant Segment Unlearning\xspace}

\newcommand{\rqref}[1]{\textbf{RQ#1}}                                   %
\newcommand{\rqanswered}[1]{%
  \unskip\nobreak\hfil\penalty50\hskip1em\null\nobreak\hfil
  \colorbox{yellow!35}{\footnotesize\textbf{RQ#1 answered}}%
  {\parfillskip=0pt\finalhyphendemerits=0\par}}

\newcommand{\cmark}{\textcolor{green!55!black}{\ding{51}}}   %
\newcommand{\xmark}{\textcolor{red!70!black}{\ding{55}}}     %
\newcommand{\pmark}{\textcolor{orange!85!black}{\ding{108}}} %

\newcommand{\hs}{h_{s}}            %
\newcommand{\hf}{h_{f}}            %
\newcommand{\ths}{\theta_{s}}      %
\newcommand{\thf}{\theta_{f}}      %
\newcommand{\rs}{r_{s}}            %
\newcommand{\rf}{r_{f}}            %
\newcommand{\fs}{f_{s}}            %
\newcommand{\ff}{f_{f}}            %
\newcommand{\delmask}{\textsc{DelMask}\xspace}
\newcommand{\segloss}{\mathcal{L}_{\text{seg}}}
\newcommand{\gu}{g_{u}}            %
\newcommand{\retain}{\mathcal{R}}  %
\newcommand{\Rspan}{\mathrm{span}\{\partial \hat{y}(x_j)/\partial\theta : j\in\retain\}}

\newcommand{\norm}[1]{\left\lVert #1 \right\rVert}
\newcommand{\bigoh}{\mathcal{O}}

\newif\ifrevmark
\ifdefined\revmarkon\revmarktrue\else\revmarkfalse\fi
\DeclareRobustCommand{\rev}[1]{\ifrevmark{\color{blue}#1}\else#1\fi}
\DeclareRobustCommand{\revon}{\ifrevmark\color{blue}\fi}

\providecommand{\artifacturl}{\url{https://anonymous.4open.science/r/CT_Unlearning-EDD5}}

\newenvironment{packeditemize}{
	\begin{list}{$\bullet$}{
			\setlength{\labelwidth}{4pt}
			\setlength{\itemsep}{0pt}
			\setlength{\leftmargin}{\labelwidth}
			\addtolength{\leftmargin}{\labelsep}
			\setlength{\parindent}{0pt}
			\setlength{\listparindent}{\parindent}
			\setlength{\parsep}{0pt}
			\setlength{\topsep}{1pt}}}{\end{list}}

\definecolor{randcol}{RGB}{214,183,165}
\definecolor{kindonlycol}{RGB}{190,143,112}
\definecolor{kindsemcol}{RGB}{123,125,103}
\definecolor{fullfpcol}{RGB}{165,162,132}
\definecolor{theorycol}{RGB}{205,203,188}

\begin{document}

\title{Continuous-Time Unlearning}

\author{%
\IEEEauthorblockN{%
\parbox{\textwidth}{\centering
Guangsheng Yu\textsuperscript{1},
Yanna Jiang\textsuperscript{2},
Minfeng Qi\textsuperscript{2},
Xu Wang\textsuperscript{1},
Qin Wang\textsuperscript{3,\Envelope}
}}
\vspace{4pt}
\IEEEauthorblockA{%
\parbox{\textwidth}{\centering
\textsuperscript{1}\textit{University of Technology Sydney}  $|$
\textsuperscript{2}\textit{City University of Macau}  $|$ \textsuperscript{3}\textit{CSIRO} 
}}
\thanks{\textcolor{teal}{\ding{46}} This work has been accepted for publication at NDSS 2027.}
}

\maketitle

\begin{abstract}
Continuous-time (CT) models use shared dynamics over time, making \rev{local} retrospective unlearning of a single temporal segment difficult without affecting retained behavior. We find that CT segment unlearning is close to an empirical worst case, with little retain-preserving freedom for local parameter edits. This motivates a prospective design that isolates deletable content from shared parameters in advance.

We present CISU (Controlled-Invariant Segment Unlearning), a CT architecture that quarantines designated deletable units in keyed fast-state blocks that the protected slow backbone never reads or learns from. Removing a block therefore provides exact, granular, and constant-cost deletion without changing retained outputs, independent of the integration step size.

Our evaluation across six datasets shows that CISU preserves retained utility, while membership-inference attacks return to chance after deletion. CISU also supports data-quality correction, matching clean retraining with $\bigoh(1)$ deletion, while retrospective methods fail to recover the lost utility. The code is hosted at \artifacturl.

\end{abstract}

\section{Introduction}
Continuous-time (CT) models such as neural ODEs, liquid time-constant networks,
and continuous state-space models process trajectory streams from wearable
sensors, weather stations, and robot
telemetry, including recent embedded and drone
deployments~\cite{rubanova2019latentode,hasani2021ltc,liquidai2025lfm2,chahine2023flight}.
Measurements arrive over continuous time, and even when observation times are
irregular, the recorded values remain part of one evolving trajectory rather
than independent training examples.

\begin{figure}[t]
\centering
\includegraphics[width=0.95\linewidth]{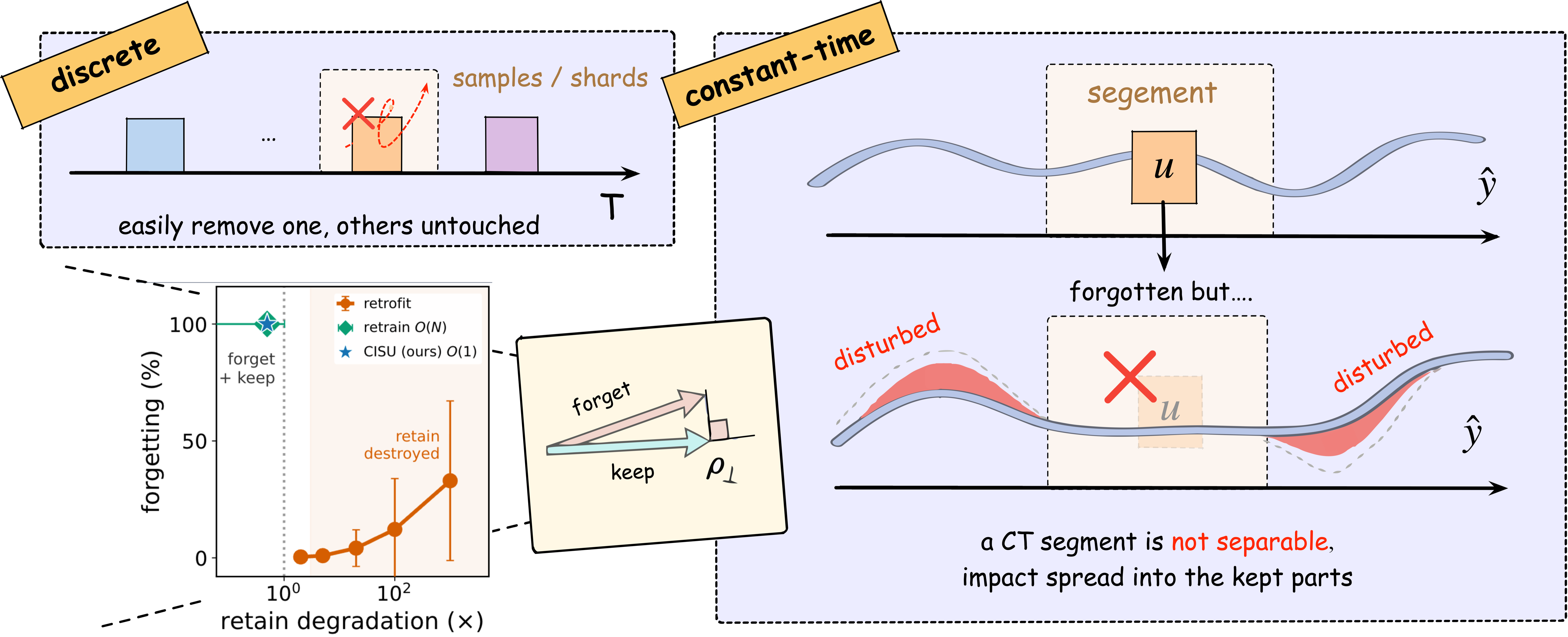}
\caption{\textbf{Why a CT segment is not a discrete unit.}
Removing a discrete shard leaves the others untouched, but a CT segment lies
inside one evolving trajectory, so removing it disturbs outputs outside the
target interval. \rev{Local} retrospective edits therefore buy forgetting with retained
degradation, while \sys\ reaches full forgetting at $\bigoh(1)$ cost.}
\label{fig:obstruction}
\end{figure}

Deletion requests may nevertheless target only part of that trajectory. A
subject wears an activity sensor for a week, then withdraws consent for one
afternoon. Similar requests arise from sensor drift, mislabeled
maneuvers, and poisoned windows. Removing the whole trajectory would also
discard the valid data outside the target interval, so we study
\emph{within-trajectory segment unlearning}, removing the learned influence of a
designated interval while retaining the rest of the same trajectory and every
other trajectory (Fig.~\ref{fig:obstruction}). GDPR Art.~7(3) provides the right
to withdraw consent and Art.~17 a right to erasure under stated
conditions~\cite{gdpr2016}.

Machine unlearning answers such requests along two lines. \emph{Retrospective}
methods edit a model that has already absorbed the
data~\cite{guo2020certified,sekhari2021remember}. \emph{Prospective} methods
instead structure the training so that a later request touches only a bounded
part of the model. SISA is one such method, partitioning data into shards so
that a deletion retrains only the affected shard~\cite{bourtoule2021sisa}. However,
both lines remove discrete units such as shards, samples, features, or
labels~\cite{thudi2022auditable,warnecke2023features,yu2025split}. When one
trajectory forms one training example, sample-level unlearning removes the whole
trajectory rather than one interval within it.

A CT model carries a hidden state whose dynamics couple the timestamps within a
trajectory, so no single timestamp is an independent deletion unit. Input within the target interval changes that state and
can therefore affect outputs after the interval ends. During training, the
segment loss updates the same vector field and readout that produce outputs at
other times and on other trajectories. We call the outputs outside the target
interval the \emph{retained outputs}. A retrospective edit must therefore act on
model components that also determine retained outputs
(Fig.~\ref{fig:obstruction}). To our knowledge, no prior work addresses the
exact removal of a continuous interval from within a single CT trajectory.

To quantify this coupling, we analyze parameter changes to first order around
the trained model, approximating each output by its linear response to a small
change. Such a \rev{\emph{local} edit} preserves the retained
outputs only if it moves in a direction to which those outputs are locally
insensitive, that is, in the null space of the retained-output Jacobian. It can
alter the target segment only if the segment's forget direction has a component
along such a direction. We call the normalized magnitude of this component the
retain-orthogonal fraction $\rho_\perp$. It determines whether a
first-order retain-preserving edit exists, independently of the optimizer. The
same geometry also gives a lower bound on the retained-output disturbance
required for an effective local edit. The endpoint we want is stronger than
merely changing the segment objective:

\vspace{3pt}
\emph{Can an operator remove one interval of one trajectory \textbf{exactly},
leaving every retained output untouched, without the cost of full retraining?}
\vspace{3pt}

\noindent We split this into two
research questions (RQs).

\begin{packeditemize}

\item\textbf{RQ1.} \emph{When a segment has already been absorbed into a
trained CT model, how much freedom does a retrospective local parameter
edit have to change the target segment while preserving all retained outputs?}

\item\textbf{RQ2.} \emph{If this local retain-preserving freedom is
insufficient, can a CT model be designed prospectively so that segments
designated before backbone absorption can later be deleted exactly,
granularly, and in constant time without changing any retained output?}

\end{packeditemize}

\smallskip\noindent\textbf{\rev{Local} retrospective editing leaves almost no usable freedom.}
Once a segment has been absorbed into a trained CT model, the same model
components influence both the target segment and retained outputs. Across all
continuous-time settings we test, the retain-orthogonal fraction $\rho_\perp$ remains
close to zero, and the pattern persists with increased model capacity and
training to convergence. Even at $35\times$ over-parameterization, $\rho_\perp$
is at most $0.116$. Retrospective edits therefore achieve
stronger forgetting only by degrading retained utility
(Fig.~\ref{fig:obstruction}).

\smallskip\noindent\textbf{Deletion freedom must be provisioned in advance.}
Potentially deletable content must not enter the protected backbone state, since
the dynamics would propagate it forward, and must not update the shared
parameters, since training would spread it to every retained output. Confining
it to an independently removable component closes both channels. Exact segment deletion therefore requires isolation before the designated content reaches the shared backbone.

\smallskip\noindent\textbf{Our construction.}
Following this requirement, we present \textit{Controlled-Invariant Segment Unlearning} (\sys), a prospective CT architecture consisting of a protected \textit{slow backbone} and a collection of keyed \textit{fast blocks}. The slow backbone carries the retained outputs, reads a quarantined input that excludes editable segments, and is trained only on retained data. Each keyed fast block is assigned to one
editable segment and is fitted on that segment. The designation may occur online as a segment arrives, so the interval need not be known at deployment.
It may read a copy of the slow state as input, but the block has no forward path into the slow dynamics, no gradient path into the slow parameters, and no dependency on any other fast block. A fixed output gate restricts each block's contribution to the time points designated for its segment. Deletion removes a segment by zeroing its keyed block.

Under the theorem assumptions, zeroing a keyed block produces exactly the same
outputs as a counterfactual model with the same protected backbone and surviving blocks, but in which the deleted block was never trained. This equality holds at every output time and at any integration step size, and each segment can be deleted on its own.
With a fixed model size and training schedule, deleting a CISU segment touches
only one fixed-size block and therefore costs $\bigoh(1)$ in the number of training timesteps $N$. Full retraining instead costs $\bigoh(N)$, while SISA costs $\bigoh(N/S)$ for $S$ balanced shards because it retrains the affected shard.

\smallskip\noindent\textbf{Contributions.}
We make the following contributions:

\begin{packeditemize}

\item Answering \rqref{1}, we derive the first-order condition under which a
local edit can change a CT segment without changing retained outputs, and
express its forget direction as a weighted integral of per-time
output gradients. Across six datasets and the studied model and
capacity settings, we find the fraction close to zero. We further derive
a lower bound on the retained-output disturbance of an effective local
edit and show the feasibility condition is unchanged under any
positive-definite parameter metric (\S\ref{sec:obstruction}).

\item Answering \rqref{2}, we present \sys, which combines a protected slow
backbone with independently removable fast blocks using a block-triangular state
split, gradient isolation, and output-keying. Under the theorem
assumptions, deleting one keyed block reproduces the counterfactual model in
which that block was never trained. This segment-granular guarantee
holds at every integration step size, costs $\bigoh(1)$ in the number of
training timesteps, and supports both recurrent fast blocks and static keyed adapters
(\S\ref{sec:construction}).

\item We evaluate \sys\ on six datasets spanning wearable activity
classification and five forecasting domains. Membership signal returns to
chance after \sys\ deletion, but remains detectable in a matched control that
uses the same keyed blocks without quarantining the backbone. Exact deletion
also holds when a recorded subject is used as the deletion target. For
data-quality deletion, \sys\ matches the utility recovered by clean retraining,
with an isolation tax within measurement noise at the operating point
(\S\ref{sec:evaluation}).

\end{packeditemize}

\section{Background and Related Work}
\label{sec:background}

We briefly review the background and prior work most relevant to CT segment unlearning

\smallskip
\noindent\textbf{Continuous-time sequence models. }
A CT sequence model carries hidden state $h(t)$ governed by a
learned vector field, $\dot{h}(t) = f_\theta(h(t), x(t))$, and emits outputs
through a readout $\hat{y}(t) = r_\theta(h(t))$. Neural ordinary differential
equations (ODEs) and latent-ODE models fit irregularly sampled
trajectories~\cite{rubanova2019latentode}, and liquid time-constant (\textsc{Ltc})
networks extend this family by making the per-channel time constant
input-dependent~\cite{hasani2021ltc}. For unlearning, the relevant property is
that one vector field $f_\theta$ is shared across every trajectory in the training set, so the influence of any \rev{training segment} is distributed across
all $\theta$.

\smallskip\noindent\textbf{Machine unlearning and certified removal. }
Machine unlearning removes a training example's influence from a trained model.
Exact approaches retrain on the surviving data, while SISA bounds that cost by
retraining only the affected shard~\cite{bourtoule2021sisa}. Approximate
approaches edit the parameters directly and certify closeness to retraining,
typically with $(\epsilon,\delta)$-style guarantees~\cite{guo2020certified,sekhari2021remember}.
A related line repairs mislabeled or anomalous windows without full
retraining~\cite{du2019lifelong}. Recent work characterizes when cheap unlearning is
possible, and proves that retained loss stays locally invariant exactly
for edits orthogonal to the span of retain gradients~\cite{gu2025geometric}.
Complementary work studies the feasibility of unlearning versus retraining and
the entanglement between forget and retain
objectives~\cite{whentoforget2025,retainforget2026,remaingeometry2024}.
Those results are retrospective and generic, and they leave open where a CT
segment's forget direction lies relative to the retain-safe subspace. We measure
that it lies almost entirely in the span of the retain gradients, with a
retain-safe residual near zero (\S\ref{sec:obstruction}).

\smallskip\noindent\textbf{Unlearning by architectural design. }
When retrospective removal is difficult, the model is instead designed so that unlearning
is cheap, and these designs differ in the unit they isolate. SISA isolates a
shard~\cite{bourtoule2021sisa}\rev{, SAFE links shards through a shard graph~\cite{dukler2023safe}, and S3T trains
parameter-efficient layers sequentially on disjoint data slices~\cite{chowdhury2025s3t}}. \rev{Mixture-of-experts unlearning updates expert
weights while stabilizing the router}~\cite{seuf2024,grip2026}, and
key-deletion methods bind each instance's memory to a key that is then
discarded~\cite{munkey2026}. Continual-learning parameter isolation reserves
disjoint parameters per task~\cite{packnet2018}, while reinforcement unlearning
revokes whole training environments from an agent~\cite{ye2025reinforcement}.
\sys\ operates at a finer granularity than these designs
(Table~\ref{tab:qual}). Its deletable unit is a within-trajectory
\emph{segment}, unlearned in $\bigoh(1)$ and exact by construction. Prior
token- and key-based methods isolate discrete records or tokens, whereas this
unit is a continuous interval propagating through a shared CT flow and invariant
under integration-grid refinement. An obstruction specific to this setting
\emph{motivates} the design (\S\ref{sec:obstruction}).

\smallskip\noindent\textbf{Control-theoretic view. }
Control theory has a standard vocabulary for isolating an unwanted
influence from a protected output, and our construction follows it.
Disturbance decoupling asks whether a disturbance can be confined to a subspace
that the protected output never observes. The problem is solvable exactly when
the disturbance direction lies in a controlled-invariant subspace contained in
the kernel of the output map~\cite{wonham1985linear,basile1992controlled}.
Retrospective segment unlearning is a disturbance-decoupling problem with no
usable local freedom in the CT regimes we measure, since the forget direction is
observable from the retain output. Observable here means that following that
direction changes the retained output, so no retain-preserving edit achieves
effective forgetting. \sys\ supplies that missing structure,
confining the deletable content to a state block the protected dynamics never
read. This block is the controlled-invariant subspace that disturbance
decoupling requires.

\begin{table}[t]
\centering
\caption{Qualitative comparison of unlearning strategies.}
\label{tab:qual}
\begin{threeparttable}
\footnotesize\setlength{\tabcolsep}{4pt}
\resizebox{\columnwidth}{!}{%
\begin{tabular}{cccccc}
\toprule
& \textbf{Segment} & \textbf{$\bigoh(1)$} & & \textbf{CT-} & \textbf{\rev{Applies}} \\
\textbf{Method} & \textbf{granular} & \textbf{delete} & \textbf{Exact} & \textbf{native} & \textbf{\rev{post hoc}} \\
\midrule
Retrain (oracle)        & \cmark & \xmark & \cmark & \cmark & \cmark \\
Influence / scrubbing   & \xmark & \cmark & \pmark & \xmark & \cmark \\
SISA~\cite{bourtoule2021sisa}          & \xmark & \xmark & \cmark & \xmark & \xmark \\
MoE-unlearn~\cite{seuf2024}            & \xmark & \pmark & \pmark & \xmark & \rev{\cmark} \\
Key-deletion~\cite{munkey2026}         & \xmark & \cmark & \cmark & \xmark & \xmark \\
CL isolation~\cite{packnet2018}        & \xmark & \cmark & \cmark & \xmark & \xmark \\
\rowcolor{takeawayblue!40}\textbf{\sys} (ours)    & \cmark & \cmark & \cmark & \cmark & \xmark \\
\bottomrule
\end{tabular}%
}
\tpnw{\columnwidth}
\begin{tablenotes}[flushleft]
\scriptsize
\item[] The comparison focuses on continuous-time segment deletion. \cmark, \pmark, and \xmark\ denote yes, partial or coarse support, and no, respectively.
\end{tablenotes}
\end{threeparttable}
\end{table}

\smallskip\noindent\textbf{Positioning. }
\sys\ belongs to the designs that make deletion cheap by isolating removable
information, and its isolation mechanism is architecture-agnostic. We are not
aware of prior work that gives an exact, grid-invariant, and constant-time
deletion guarantee for CT segment deletion (\S\ref{sec:construction}).

\section{Problem Setup and Threat Model}
\label{sec:problem}

We formalize the continuous-time segment unlearning problem and define the operating and threat models.

\subsection{The Continuous-Time Unlearning Problem}
A CT model with parameters $\theta$ maps a trajectory $x_i(\cdot)$ to a hidden
state $h(t)$ and a per-time output $\hat{y}(t)=r_\theta(h(t))$, using one vector
field shared across all trajectories. We call each evaluation point $(i,t)$, one
trajectory at one time, a \emph{cell}. A \emph{deletable unit} $u=(i,[t_a,t_b])$
is a designated time segment of one trajectory, for example a privacy-withdrawn
window, a corrupted sensor interval, or a mislabeled maneuver. A deletion
request asks to remove $u$'s influence so that the model no longer reflects $u$
(forget), all other outputs, which together form the model's \emph{retained
behavior}, are unchanged (retain), and the operation is cheaper
than full retraining (efficiency).

We distinguish two regimes:
\begin{packeditemize}
\item In the \emph{retrospective} regime, the model is already trained, without any provision for deletion, and unlearning must edit $\theta$ post hoc. \S\ref{sec:obstruction} shows that, in the local-editing regimes we measure, such an edit leaves almost no retain-preserving freedom for a CT segment. 
\item In the \emph{prospective} regime, the model is designed before training and the selected segments are isolated before their information reaches the shared backbone, so that these selected segments can later be removed exactly. \sys\ targets this regime.
\end{packeditemize}

The same formulation covers privacy-driven and data-quality deletion. In the
privacy setting the unit carries information that must later be withdrawn. In
the data-quality setting it is a corrupted interval, such as a calibration
drift, a stuck-at reading, or a transient spike.
Deletion then \emph{succeeds} when removing the corrupted segment restores the
clean-retrain utility on the affected trajectories while the other trajectories
stay unchanged. Repairing the window to a corrected value is instead an update
of the segment's keyed block (\S\ref{sec:construction}).

\subsection{Operating Model}
Before training, the operator designates as editable the segments that may later require unlearning, without knowing which of them will eventually be deleted. Each designated segment is isolated from the shared backbone and routed to its own keyed state block, while the backbone trains only on the ordinary, non-editable data. This separation makes exact prospective deletion possible.

Deletable units may also arrive after initial training.
\S\ref{sec:online} extends the operating model to the \emph{online} setting, where the
slot interface is provisioned in advance and new segments bind to unused
slots. Binding must occur before information from that segment reaches the
shared backbone. Once isolated, any provisioned segment can later be deleted by
removing its keyed block. The operator may delete any subset of provisioned
segments on demand.
Under the assumptions of \S\ref{sec:construction}, each deletion is exact and
retain-preserving, with $\bigoh(1)$ cost, for data entering through the
provisioned editable interface.

\subsection{Threat Model}
For the privacy evaluation, we consider a release-based membership adversary.
The defended object is the sanitized inference-only artifact
released after deletion. Before release, the operator purges the deleted unit's
keyed block and all unit-specific material. That material includes parameters
and gates together with slot identifiers and metadata. No training-time state is
exposed.

The adversary holds the candidate unit's data and queries only the released post-deletion artifact through its inference interface.
The pre-deletion model is not exposed to the adversary, and we use it only to verify that the unit was memorized before deletion.
Privacy deletion is empirically successful when the evaluated attacks show no detectable membership advantage on the released artifact while retained behavior is preserved. 
We evaluate the loss-threshold attack of
Yeom et al.~\cite{yeom2018privacy}, LiRA~\cite{carlini2022lira}, and
RMIA~\cite{zarifzadeh2024rmia} before and after deletion.
\S\ref{sec:eval-adaptive} adds two construction-aware diagnostics.
\rev{We further consider a white-box attacker who knows the architecture, the segment
location, and the inputs, and who runs gradient-based reconstruction on the released artifact.
The post-deletion model equals a model that never trained the deleted block
(\S\ref{sec:construction}), and every attack therefore performs identically on both
(Appendix~\ref{app:adaptive}).}

\smallskip\noindent\textbf{Non-goals. } We assume an honest operator who executes
the deletion and releases the sanitized artifact. Verifiable deletion and side
channels outside the model's inference outputs are future work. An adversary holding a pre-deletion query oracle, an archived
checkpoint, or both the pre- and post-deletion snapshots is outside this release
model.

\section{Retrospective Segment Unlearning}
\label{sec:obstruction}

This section studies whether a retrospective local edit can forget one segment while preserving retained outputs. We first characterize the first-order condition for such an edit and quantify the available retain-preserving freedom by the retain-orthogonal fraction $\rho_\perp$. We then measure this quantity for CT segments and find it close to zero across models and domains, indicating that effective forgetting entails retained disturbance in these regimes. We further show that segment correction faces the same obstruction, motivating our isolation design.
Proofs of the formal results are deferred to Appendix~\ref{app:proofs}.

\subsection{The Equivalence and its Worst Case}
For $u=(i,[t_a,t_b])$, let
$\segloss(\theta)=\int_{t_a}^{t_b}\ell(\hat y_i(t;\theta),y_i(t))\,dt$ be its
segment loss and let $\gu=\nabla_\theta\segloss(\theta)$ be its forget
direction. Let $\retain$ denote the retained outputs. We use increasing
$\segloss$ as the local anti-fitting objective in this section. Exact deletion
is evaluated through oracle equality and membership attacks in
\S\ref{sec:construction} and \S\ref{sec:evaluation}.

\begin{proposition}[Retain-invariance equivalence]
\label{prop:equiv}
To first order, a parameter edit $\Delta\theta$ leaves every retained output
unchanged if and only if $\Delta\theta$ is orthogonal to
$\Rspan$. Consequently, a retain-preserving forget edit exists if and only if $\gu$
has a nonzero component orthogonal to that span.
\end{proposition}

\begin{definition}[Retain-orthogonal fraction]
\label{def:rho}
Let $J_\retain$ stack the retain output-gradients
$\{\partial \hat{y}(x_j)/\partial\theta : j\in\retain\}$ as rows, and let
$P_\retain$ be the orthogonal projector onto their row space. The
\emph{retain-orthogonal fraction} of the forget direction is
\begin{equation}
\label{eq:rho}
\rho_\perp(\gu) = \frac{\norm{(I - P_\retain)\,\gu}}{\norm{\gu}} \in [0,1].
\end{equation}
A retain-preserving forget edit of nonzero size exists if and only if
$\rho_\perp(\gu) > 0$, so $\rho_\perp(\gu)$ measures the first-order
retain-preserving freedom available to the edit, which we refer to as its
\emph{slack}.
\end{definition}

Proposition~\ref{prop:equiv} is a standard first-order
fact~\cite{whentoforget2025,gu2025geometric}. It leaves open
\emph{how much} of $\gu$ escapes the retain span in a given setting, which we
quantify for CT segments. When the orthogonal component is sizeable, a
first-order retain-safe target edit exists. When it vanishes, no first-order
local edit separates progress on this objective from disturbing the retained
behavior, motivating the prospective design of \S\ref{sec:construction}.
A retain-budgeted local edit, one representative gradient ascent
with a retain-descent term, raises forgetting only by degrading the retained
behavior by orders of magnitude, whereas a full retrain and the construction of
\S\ref{sec:construction} reach full forgetting with that behavior preserved. Any
optimizer whose first step remains within the same first-order retain-invariant model
faces the same floor for the measured segment objective, though nonlinear
multi-step paths remain unconstrained.

\begin{figure}[!t]
\centering
\subfloat[Over-parameterization]{\includegraphics[width=0.44\columnwidth]{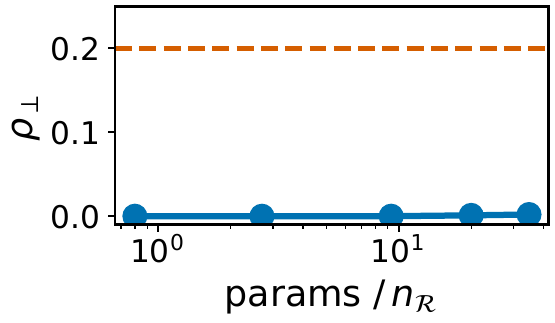}\label{fig:rho-a}}\hfil
\subfloat[SVD tolerance]{\includegraphics[width=0.44\columnwidth]{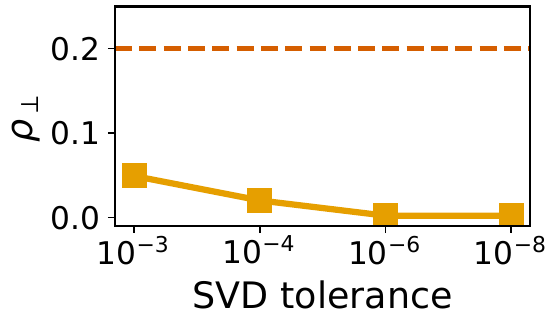}\label{fig:rho-b}}\\[2pt]
\subfloat[Per configuration]{\includegraphics[width=0.44\columnwidth]{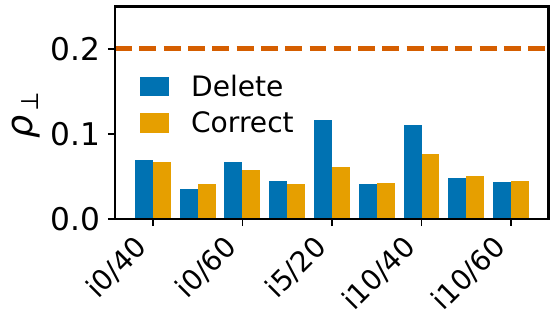}\label{fig:rho-c}}\hfil
\subfloat[By segment window]{\includegraphics[width=0.44\columnwidth]{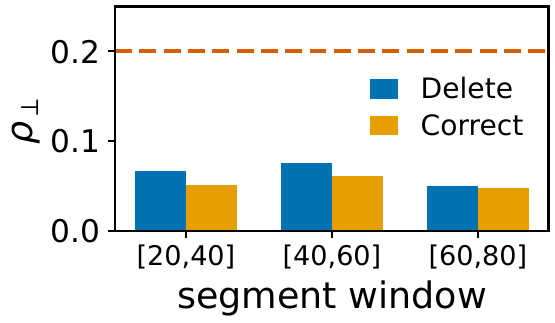}\label{fig:rho-d}}
\caption{Retain-orthogonal fraction $\rho_\perp$ of the forget direction, with the dashed line at the
$0.2$ usable-slack threshold. \protect\subref{fig:rho-a} uses a randomly
initialized model. \protect\subref{fig:rho-c} and~\protect\subref{fig:rho-d}
compare deletion against a distance-matched correction on a trained $35\times$
over-parameterized model across nine (sample, segment) configurations.}
\label{fig:rho}
\end{figure}

\begin{lemma}[First-order disturbance coercivity]
\label{lem:floor}
Let $g_{\mathrm{t}}\neq 0$ be any target-edit direction with retain-orthogonal
fraction $\rho_\perp=\rho_\perp(g_{\mathrm{t}})<1$, and let $\sigma_{+}$ be the
smallest nonzero singular value of the retain Jacobian $J_\retain$. Any edit
$\Delta\theta$ with $\norm{\Delta\theta}\le B$ and
$\langle g_{\mathrm{t}},\Delta\theta\rangle\ge\mu>0$, which is feasible only if
$B\ge\mu/\norm{g_{\mathrm{t}}}$, induces a retain disturbance
\begin{equation}
\label{eq:floor}
\norm{J_\retain\,\Delta\theta}\ \ge\
\sigma_{+}\,\frac{\max\!\big(0,\ \mu-\rho_\perp\norm{g_{\mathrm{t}}}B\big)}
{\sqrt{1-\rho_\perp^{2}}\,\norm{g_{\mathrm{t}}}}.
\end{equation}
\end{lemma}

The right-hand side of~\eqref{eq:floor} is nonincreasing in the edit budget $B$.
At the smallest feasible budget $B=\mu/\norm{g_{\mathrm{t}}}$ it equals
$\sigma_{+}\,\mu\sqrt{(1-\rho_\perp)/(1+\rho_\perp)}/\norm{g_{\mathrm{t}}}$, which
tends to $\sigma_{+}\mu/\norm{g_{\mathrm{t}}}$ as $\rho_\perp\to0$. Here $\mu$ is
a first-order anti-fit effect, the local increase of the segment loss along the
edit, so Lemma~\ref{lem:floor} quantifies the cost of first-order progress on
that objective. Taking $g_{\mathrm{t}}=\gu$ instantiates the segment's own
anti-fit objective and taking a correction direction instantiates repair, so the
same floor governs the delete-equals-correct finding below. The bound is
informative to the extent that $J_\retain$ is well-conditioned on its row space,
that is, $\sigma_{+}$ is bounded away from zero, and we report $\sigma_{+}$
alongside $\rho_\perp$.

The first-order obstruction is also metric-invariant. A positive-definite preconditioner
(a Riemannian or natural-gradient metric) changes the steepest-ascent direction but leaves
$\ker J_\retain$ and the existence condition $\gu\notin\Rspan$ unchanged, so it holds under
any such metric (Appendix~\ref{app:metric}), while the numerical values of
$\rho_\perp$ and $\sigma_{+}$ are read in the model's native parameterization.

\subsection{CT Segments Lie at the Worst Case}
We measure the retain-orthogonal fraction of $\gu$ directly
(Definition~\ref{def:rho}) across random-init and trained models, under- and
over-parameterized (Fig.~\ref{fig:rho-a}). Across every regime it stays between
$0.000$ and $0.116$, indistinguishable from zero relative to the in-span component.
Widening the network to $35\times$ more parameters than retain constraints, or
training to convergence, never raises $\rho_\perp$ above the empirical
usable-slack threshold of $0.2$. The measurement uses a robust singular-value decomposition of the retain
Jacobian, so the residual reflects the curve geometry and is not an artifact of the conditioning.
The Jacobian has $\sigma_{\max}\approx11$ and condition number $\approx4{\times}10^{6}$.
The Lemma~\ref{lem:floor} floor is read on the retained row space where $\sigma_{+}$
stays above the truncation, and sweeping that tolerance over $10^{-3}/10^{-4}/10^{-6}$
keeps $15$ to $109$ retain directions and moves $\rho_\perp$ only within
$0.049/0.020/0.002$ (Fig.~\ref{fig:rho-b}).

The residual also stays near zero on real
data. A trained \textsc{Ltc} of the construction's width on the five forecasting domains has
$\rho_\perp$ below $0.003$ (robot locomotion, water treatment, chaotic dynamics, and the
weather and equity-volatility series), with random initialization below $0.001$,
all far below threshold and measured on a subsampled retain set of $2048$ cells.
Without truncation a subsample can only enlarge the residual, so the measurement
over-estimates $\rho_\perp$ relative to the full retain set. 
A CT segment therefore lies near the low-slack limit of Proposition~\ref{prop:equiv}. This answers \rqref{1}: retrospective local editing leaves little retain-preserving freedom in the regimes we study, and the measured residual is insufficient to achieve effective forgetting without disturbing retained outputs.\ \rqanswered{1}

\smallskip\noindent\textbf{The continuous-time form.} 
Under standard smoothness, with the solution map differentiable in $\theta$ and
differentiation under the integral valid, the forget direction is an
exact weighted integral of the segment's own per-time output gradients,
\begin{equation}
\label{eq:forget-identity}
\gu = \int_{t_a}^{t_b} D_\theta \hat{y}_i(t)^\top\, \ell'(t)\, dt,
\end{equation}
where $\ell'(t)=\nabla_{\hat y}\ell(t)$ is the gradient of the per-time loss with
respect to the output, a scalar derivative when the output is scalar, and $D_\theta
\hat{y}_i(t)$ is the output Jacobian. The adjoint
sensitivity method expands it as
\begin{equation}
\label{eq:adjoint}
\begin{split}
D_\theta \hat{y}_i(t) = {} & \partial_\theta r_\theta(h_i(t))
  + \lambda_t(0)\,\partial_\theta h_i(0) \\
  & + \int_0^t \lambda_t(s)\,\partial_\theta f_\theta(h_i(s),x_i(s))\,ds,
\end{split}
\end{equation}
with the adjoint $\lambda_t$ solving $-\dot\lambda_t(s)=\lambda_t(s)\,\partial_h
f_\theta(h_i(s),x_i(s))$ and $\lambda_t(t)=\partial_h
r_\theta(h_i(t))$~\cite{chen2018neuralode}. Equation~\eqref{eq:forget-identity}
makes the entanglement explicit, since forgetting the segment moves $\theta$ along a
combination of the same per-time output gradients that generate the nearby
retained outputs.

\begin{remark}[What is proven and what is measured]
A continuity bound (Appendix~\ref{app:ctfloor}) keeps the residual small only when nearby
retained times on the same trajectory closely surround the segment and the output-gradient
curve $t\mapsto D_\theta\hat{y}_i(t)$ is smooth. Continuity alone does not imply a small residual, since a
curve whose interior turns away from colinear endpoints keeps $\rho_\perp$ large. The
near-zero values $\rho_\perp\in[0.002,0.12]$ are therefore an empirical finding, controlled
by the low-rank geometry of that curve, which we measure directly. The same geometry marks
the escapable corner, where a segment whose gradient curve leaves the retain span keeps
usable slack, the atypical or fast case revisited in \S\ref{sec:discussion}.
\end{remark}

\smallskip\noindent\textbf{Correction is as entangled as deletion.}
Changing a segment to a corrected value, rather
than nulling it, does not escape the obstruction. At a matched
input-perturbation distance, the forget direction for a correction has the same
retain-orthogonal fraction as the forget direction for a deletion. Across nine
(sample, segment) configurations the two are empirically indistinguishable
(Fig.~\ref{fig:rho}). The obstruction is a property of any local single-segment
edit, deletion and correction alike. Operators often need to repair a mislabeled
window rather than erase it~\cite{du2019lifelong}.

\smallskip\noindent\textbf{Consequence.}
Proposition~\ref{prop:equiv}, the measured worst-case residual, and
the delete-equals-correct finding support the same design conclusion. Because the measured retain-orthogonal slack is near
zero, an unconstrained CT model leaves little freedom for a first-order retain-safe local edit toward the
measured segment objective in the regimes we study.
Reliable unlearning must therefore be built into
the architecture, so that the deletable content was never entangled with the
retained behavior. \S\ref{sec:construction} carries out that
construction, which Proposition~\ref{prop:ddp} casts as a disturbance-decoupling
of the deletion error system. Proposition~\ref{prop:equiv} stands outside
that construction. It fixes the criterion for a retain-preserving edit.

\begin{remark}[Scope]
Our contribution is not a new generic impossibility result. Rather, we locate
CT unlearning at its empirical worst case, show that correction inherits the
same obstruction, and motivate prospective design. The escapable corner connects to the time-constant
analysis in \S\ref{sec:discussion} and Appendix~\ref{app:timeconst}.
\end{remark}

\section{\sysfull}
\label{sec:construction}

\begin{figure}[t]
\centering
\includegraphics[width=0.95\linewidth]{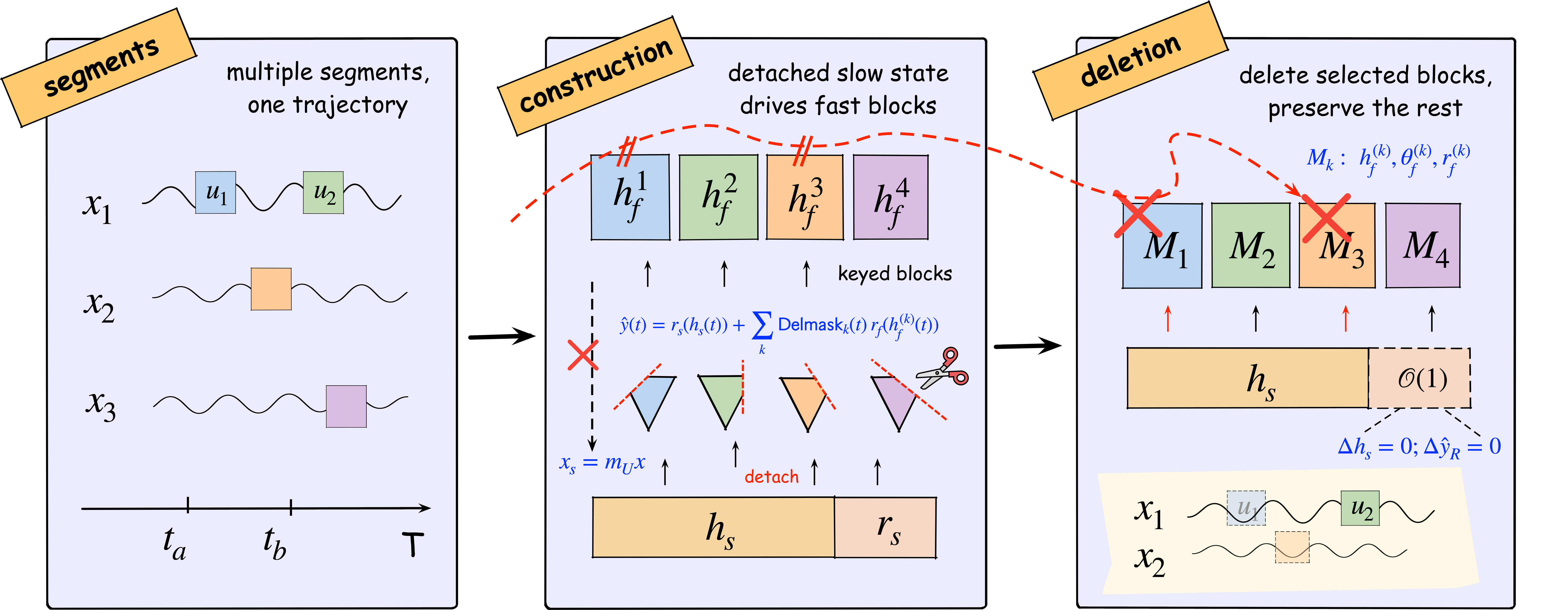}
\caption{\textbf{\sys\ architecture.} Deletable segments (\textit{left}) are assigned to gated fast
blocks that cannot affect the slow backbone (\textit{center}). Deletion zeros selected
blocks while preserving every retained output at $\bigoh(1)$ cost (\textit{right}).}
\label{fig:architecture}
\end{figure}

\sys\ enables exact segment deletion by isolating designated content from the shared backbone before it is absorbed. It combines a block-triangular state split, gradient isolation, and output-keying, so each deletable segment is confined to its own keyed block and can be removed without affecting retained outputs. Fig.~\ref{fig:architecture} gives an overview.

\smallskip\noindent\textbf{Block-triangular state split.}
Split the hidden state into a slow backbone $\hs$ and one or more fast blocks
$\hf$, make the dynamics block-triangular so the slow update does not read the fast
state, and feed the slow field a quarantined input $x_s$,
\begin{equation}
\label{eq:blocktri}
\begin{gathered}
\dot{\hs} = \fs(\hs, x_s), \qquad
\dot{\hf} = \ff(\hs, \hf, x),\\
x_s(t)=m_U(t)\,x(t).
\end{gathered}
\end{equation}
The input gate $m_U(t)$ is one outside the designated deletable units and zero
inside them, so the slow field integrates no deletable-unit content. It is fixed
by the editable set $U$ of provisioned deletable units, is independent of which units are later deleted, and is the
same in the trained model and the deletion oracle. \rev{Each fast block needs the
input $x$ to fit the deletable content keyed to it, and reads $x$ with the other deletable units masked.} The slow block
is thus driven only by its own state and the quarantined input, the fast block is
driven by the slow state but never drives it, and~\eqref{eq:blocktri}
closes the slow dynamics in $\hs$, which the fast block never enters.
Proposition~\ref{prop:ddp} identifies the fast-error manifold $\{e_s=0\}$ as forward invariant and unobservable
from the retained output.

Its trajectory is independent of the fast parameters $\thf$, so deleting $\thf$
cannot change $\hs$, which we confirm structurally ($\norm{\Delta\hs}=0$ to machine
precision against a non-triangular control that degrades the retained behavior,
Appendix~\ref{app:ablation}). This split closes the protected \emph{state} against the deletable one
structurally, before any optimization.

\begin{definition}[Slow/fast split]
\label{def:split}
A \sys\ model splits the hidden state as
$h=(\hs,\hf^{(1)},\dots,\hf^{(K)})$. The \emph{slow backbone}
$(\hs,\ths,\fs,\rs)$ evolves by $\dot{\hs}=\fs(\hs,x_s)$ and reads no fast
state and no fast parameter. Each \emph{fast block}
$(\hf^{(k)},\thf^{(k)},\ff,\rf)$ is keyed to one deletable unit $u_k$,
evolves by $\dot{\hf}^{(k)}=\ff(\hs,\hf^{(k)},\rev{x^{(k)}})$ \rev{on the input
$x^{(k)}=(1-\sum_{j\neq k}\delmask_j)\,x$ that masks every other unit's interval}, reads no state, output,
or parameter of any other block, and contributes to the output only through
its gate $\delmask_k$ as in~\eqref{eq:keying}.
\end{definition}

\smallskip\noindent\textbf{Retain-only backbone via gradient isolation.}
Structural independence of the \emph{state} must be matched in the
\emph{parameters}, so the backbone $\ths$ must also carry no information about the deletable
data. We enforce this in three places. First, the slow field reads the quarantined
input $x_s$ of~\eqref{eq:blocktri}, so the slow trajectory never integrates
deletable-unit input and a retain loss at a later time carries no gradient into
$\ths$ through that interval. Second, the slow readout is detached on the deletable
cells, so the deletable loss does not flow into $\rs$. Third, where the slow state
feeds the fast block we pass a detached copy, $\ff(\hs.\text{detach}(), \hf, x)$, so
the deletable loss cannot backpropagate into $\ths$ through the fast block. All
three are necessary. Without the input quarantine the post-segment retain loss
reaches $\ths$ through the slow flow across the deletable unit. Without the
detachments, the canary gradient reaches $\ths$ through the readout or the fast
block's dependence on $\hs$. With all three enforced, the gradient of any deletable
content into $\ths$ is zero, from both the deletable loss and the retain loss. 
Under the staged schedule of Algorithm~\ref{alg:cisu}, the backbone is therefore exactly the output of the retain-only Stage-1 training problem.

\smallskip\noindent\textbf{Output-keying for exact granular confinement.}
Each fast block contributes only to its designated deletable cells, through a
fixed gate \delmask,
\begin{equation}
\label{eq:keying}
\hat{y} = \rs(\hs) + \delmask \cdot \rf(\hf),
\end{equation}
with a separate keyed fast block $\hf^{(k)}$ and gate per deletable unit. Because
the gate is zero everywhere except on the unit's own cells, deleting a unit's
block changes only those cells. We verify that after deletion every
non-deletable cell, including the pre- and post-segment portions of the same
trajectory and all other trajectories, is unchanged to machine precision.
Confinement is exact, with no penalty or tuning constant.

\subsection{Training and Deletion}
Algorithm~\ref{alg:cisu} states the procedure. The slow
backbone is trained alone on the retain cells and then frozen, after which the
keyed fast blocks are trained on their segments with the frozen backbone as a
fixed base. Naive joint training underfits the
backbone, and a single global gradient clip dilutes the backbone's gradient
across the fast blocks, which produces a spurious utility penalty
(\S\ref{sec:evaluation}). Deletion of a unit is the removal of its fast block, a
constant-time operation that requires no data and no retraining.

\begin{algorithm}[!hbt]
\small
\caption{Training and deletion in \sys.}
\label{alg:cisu}
\begin{algorithmic}[1]
\Require trajectories $\{x_i\}$, editable set $U=\{u_k\}$, gates $\{\delmask_k\}$, fast blocks $\{M_k\}$
\Statex \textbf{Stage 1 (continuous-time backbone)}
\State train $\ths$ on retain cells using $\dot{\hs}=\fs(\hs,x_s)$ and readout $\rs$ \Comment{\textcolor{teal}{$x_s$ zeros deletable cells}}
\State freeze $\ths$ \Comment{\textcolor{teal}{$\ths$ never reads deletable data}}
\Statex \textbf{Stage 2 (keyed fast blocks)}
\For{each unit $u_k \in U$}
  \State train $M_k$ on $u_k$, reading the frozen $\hs$ detached
  \State key $M_k$'s output to $u_k$ through $\delmask_k$
\EndFor
\Statex \textbf{Deletion of unit $u_k$ (on demand, $\bigoh(1)$)}
\State remove $M_k$ \Comment{\textcolor{teal}{retain outputs unchanged; no data}}
\end{algorithmic}
\end{algorithm}

\subsection{Formal Guarantees}
We state the guarantees the three mechanisms provide, for the recurrent fast
block $M_k=\rf(\hf^{(k)})$ and lifted to any module satisfying
Remark~\ref{rem:flexible}. Each keyed block is self-contained
(Definition~\ref{def:split}), so the fast dynamics in~\eqref{eq:blocktri} are
block-diagonal across units. The editable set is
$U=\{u_k\}$ with gates $\{\delmask_k\}$, and outputs combine the slow backbone
with the keyed fast blocks,
\begin{equation}
\label{eq:full-output}
\hat{y}(t) = \rs(\hs(t)) + \sum_{k} \delmask_k(t)\,\rf(\hf^{(k)}(t)).
\end{equation}

\begin{definition}[Deletion oracle]
\label{def:oracle}
For an editable set $U$ and a unit $u_k\in U$, the \emph{deletion oracle} for
$u_k$ is the model produced by Algorithm~\ref{alg:cisu} with the fixed slot pool
held fixed at $U$, so the slow backbone excludes every candidate in $U$ including
$u_k$, but with the editable set reduced to $U\setminus\{u_k\}$ so that only
$u_k$'s fast block is omitted. Holding the pool fixed preserves the backbone of
$\mathcal{A}(U)$ and all other inputs.
\rev{Exactness is measured against this oracle, which is \sys\ retrained without $u_k$
and with its block slot left empty.}
\end{definition}

This is the no-$u_k$ counterfactual for the prospective training algorithm
$\mathcal{A}(U)$ with its provisioning policy held fixed. \rev{As in Ginart et
al.~\cite{ginart2019making} and SISA~\cite{bourtoule2021sisa}, exact deletion is defined relative to
the same learning algorithm.} The candidate slot is
never fitted, while the backbone, surviving blocks, seeds, data order, and all
other inputs remain the same. Holding $U$ fixed prevents the deletion target from
changing which data the backbone was permitted to learn, so the comparison
isolates precisely the target's learned contribution. An unconstrained retain-set
retrain uses a different provisioning policy and is a separate baseline in
\S\ref{sec:evaluation}.

\begin{lemma}[Slow-state independence]
\label{lem:state}
Under the block-triangular dynamics~\eqref{eq:blocktri}, the slow state satisfies
$\partial \hs(t)/\partial \thf = 0$ for all $t$, so $\hs(t)$ is a function of
$(\ths, x_s)$ alone.
\end{lemma}

\begin{lemma}[Gradient isolation]
\label{lem:grad}
With the slow field reading the quarantined input $x_s$ of~\eqref{eq:blocktri}, the
slow readout detached on deletable cells, and the slow state detached where it feeds
the fast block, and with the initial state $\hs(0)$, any input preprocessing or
interpolation on retained times, and all Stage-1 training-control decisions are functions
of the retained and quarantined data alone, the deletable content has zero gradient into the backbone from both
the deletable loss and the retain loss, and $\ths$ is trained on a slow trajectory
that never integrates deletable-unit input. Under the staged schedule of
Algorithm~\ref{alg:cisu}, where $\ths$ is trained on the retain cells and frozen
before any fast block, $\ths$ therefore equals the backbone produced by the same
retain-only Stage-1 training problem. This conclusion uses the staged schedule, since a joint optimizer can
couple $\ths$ updates across blocks even when the deletable content has no gradient
path into $\ths$.
\end{lemma}

\begin{lemma}[Keyed confinement]
\label{lem:confine}
For any cell $t$ with $\delmask_k(t)=0$, the output is independent of block $k$:
$\partial \hat y(t)/\partial \thf^{(k)} = 0$. Deleting block $k$ changes only cells
with $\delmask_k(t)=1$.
\end{lemma}

\begin{theorem}[Exact unlearning by construction]
\label{thm:exact}
Assume the following.
\emph{(A1) Triangularity.} The block-triangular
split~\eqref{eq:blocktri} holds with the quarantined slow input $x_s$.
\emph{(A2) Gradient isolation.} The gradient isolation of
Lemma~\ref{lem:grad} and the staged schedule of Algorithm~\ref{alg:cisu} hold.
\emph{(A3) Keying.} The editable gates
$\{\delmask_k\}$ are fixed, deletion-independent and pairwise disjoint. The fast
blocks share no parameters or optimizer state, and each block's dynamics and
readout read no other block's state or output.
\emph{(A4) Per-block training independence.} Conditional on shared
per-block random seeds, each block's training is deterministic, with the
trained model and the oracle using the same seeds for every surviving block. Each
block's iteration count, stopping rule, schedule, tolerances, and data order are
fixed per block and independent of the presence or progress of every other block.
\rev{Normalization statistics are fixed inputs shared by the trained model and the
oracle}, and there is no global gradient coupling across blocks during fast training.
The trained model and the oracle use the same data, initialization and recipe.
Then removing unit $u_k$'s fast block reproduces, at every cell, its fixed-pool
deletion oracle (Definition~\ref{def:oracle}), whose editable set is
$U\setminus\{u_k\}$.
\end{theorem}

Theorem~\ref{thm:exact} gives exact unlearning, an equality with the deletion
oracle at every cell, and is the continuous-time, segment-granular analogue of the
exactness that sharded retraining achieves at shard
granularity~\cite{bourtoule2021sisa}. This answers \rqref{2}. A designated
segment is deletable on demand, exactly and in constant time.\ 

\rqanswered{2}

\begin{remark}[What deletion removes]
\label{rem:delscope}
Oracle equality removes the unit's fast block and reproduces the fixed-pool
counterfactual at every cell. \rev{When several deletable units share one trajectory, each
fast block masks all other deletable intervals on that trajectory
(Definition~\ref{def:split}). A surviving block therefore never integrates the deleted
unit's input and holds none of its content, and deleting one unit remains exact and
$\bigoh(1)$ without refitting any surviving block.
Appendix~\ref{app:colocated} confirms this with a difference of exactly $0$ on $90$
configurations. With one unit per trajectory, as in our
privacy evaluation, the mask leaves each block's input unchanged.}
\end{remark}

\begin{remark}[The exactness is agnostic to the fast block]
\label{rem:flexible}
The proof of Theorem~\ref{thm:exact} uses the block-triangular
split~\eqref{eq:blocktri}, the backbone gradient isolation, the disjoint
keying, and the per-block independence hypotheses of the theorem, and never
the internal form of the fast block. Any module keyed to a unit's cells, trained
against the frozen backbone under its own per-block recipe and never read by it,
reading no other block's state \rev{or input interval},
therefore inherits the same exact deletion, whether it is a recurrent
continuous-time block isolated by~\eqref{eq:blocktri} or a static keyed adapter. The construction fixes the continuous-time backbone and leaves the
deletable module open, so parameter-isolation designs, of which sharded
training~\cite{bourtoule2021sisa} is the discrete-granularity instance, instantiate
the module at sub-interval granularity. \rev{SEUF~\cite{seuf2024}, PackNet~\cite{packnet2018},
Laguna et al.~\cite{munkey2026}, and S3T~\cite{chowdhury2025s3t} tie whole
samples or tasks to specific parameters or keys. \sys\ removes an interval inside a trajectory,
which further requires that neither the backbone state nor any surviving block reads it,
that the backbone receives zero gradient from it (Lemma~\ref{lem:grad}), and that isolation
holds at every step size (Appendix~\ref{app:grid}). A keyed control whose backbone reads the segment
still leaks after block removal (LiRA AUC $0.893$, \S\ref{sec:eval-tax}).} To our knowledge, prior work has not
provided exact deletion for a continuous-time sub-interval.
\end{remark}

\begin{corollary}[Deletion cost]
\label{cor:cost}
Given the direct slot key, deleting a block with $P_f$ stored parameters costs
$\bigoh(P_f)$ memory operations and consumes no data or optimization. It is therefore
$\bigoh(1)$ in dataset size $N$ (and in the number of other slots $K$) when the fast-block
shape is fixed. Deleting $q$ requested blocks costs $\bigoh(qP_f)$.
\end{corollary}

The structural retain-invariance is grid-invariant. Lemmas~\ref{lem:state}--\ref{lem:confine}
and Theorem~\ref{thm:exact} rest on the structural facts that $\fs$ reads no $(\hf,\thf)$,
that each fast block is self-contained, and that $\delmask_k$ selects a continuous
interval, all inherited by any integrator whose slow-path and per-block execution read
only their own declared states, the fixed-step schemes we use included. Deletion therefore holds at every such step size, the affected cells being the discretization of the
same gate on $[t_a,t_b]$ (Appendix~\ref{app:grid}). \S\ref{sec:eval-grid} confirms this empirically.

\begin{proposition}[Deletion is disturbance-decoupled from the protected output]
\label{prop:ddp}
Assume the slow field $\fs$ is locally Lipschitz in $\hs$ uniformly in the input,
the standing well-posedness condition already invoked in Lemma~\ref{lem:state}.
Let $h=(\hs,\hf)$ be the trained state and $h'=(\hs',\hf')$ the state after
deleting a fast block, and let $e=h'-h=(e_s,e_f)$ with $e(0)=0$. Under the
block-triangular split~\eqref{eq:blocktri} and output-keying~\eqref{eq:keying},
the slow error obeys the closed initial-value problem
\begin{equation}
\label{eq:errsys}
\dot{e}_s = \fs(\hs+e_s,x_s)-\fs(\hs,x_s),\qquad e_s(0)=0,
\end{equation}
whose right-hand side never reads $\hf$ or $e_f$. The deletion therefore leaves
$\hs$ and every retained output unchanged. This is the retain-invariance ($\Delta=0$)
half of Theorem~\ref{thm:exact}, and oracle equality additionally requires the
training-time gradient isolation of Lemma~\ref{lem:grad}.
\end{proposition}

\begin{remark}[Control-theoretic reading]
Proposition~\ref{prop:ddp} realizes a disturbance-decoupling pattern (after
\cite{wonham1985linear,basile1992controlled}) for the deletion error system. The
system state is the deletion error $e=(e_s,e_f)$, the deletable contribution is
the disturbance, and the retained-output error is the protected output under
the retained-output error map. The fast-error manifold $\{e_s=0\}$ is the
invariant object contained in the zero set of that output map. Proposition~\ref{prop:ddp}
formally proves this architectural invariance. The decoupling is achieved by
construction, so no control input or feedback synthesis is used. The retrospective case
(\S\ref{sec:obstruction}) admits no comparable exact state-space decoupling.
There the parameter-space slack $\rho_\perp(\gu)$ is small
(Lemma~\ref{lem:floor}), so low-disturbance local edits achieve little first-order progress.
\end{remark}

\subsection{Online Designation \& Editable Capacity}
\label{sec:online}
Before training, \sys\ provisions the deletion \emph{interface}, a slow backbone $\hs$ and a
fixed pool of $K$ keyed slots.
\begin{equation}
\label{eq:pool}
\mathcal{M}=\{M_1,\dots,M_K\},
\end{equation}
Individual segments then bind to free slots online as they arrive, so the concrete
editable set $U$ need not be known in advance. Each segment binds to a free slot
before its information is absorbed by the backbone.
Within a \emph{generation} the backbone is
held fixed, the consistency boundary that makes deletion exact, and every guarantee below is
stated against that fixed backbone. The backbone incorporates new knowledge only through the
explicit rebaseline described at the end of this section.

\smallskip\noindent\textbf{Online designation and lifelong deletion.} Pre-provisioning the
interface rather than the segments makes \sys\ deployable as a lifelong system. A
deployment policy routes each arriving segment online. A deletion-risky segment is bound to
a free slot, $u_{\text{new}}\mapsto M_k$, and trains only that slot $\thf^{(k)}$ against the
fixed backbone. An ordinary segment is buffered for the next generation rather than
absorbed into the live backbone. Writing $U_t\subseteq\{1,\dots,K\}$ for the active slots, the
output keys each active slot onto its own cells,
\begin{equation}
\label{eq:online-output}
\hat{y}(\tau)=\rs(\hs(\tau))+\sum_{k\in U_t}\delmask_k(\tau)\,M_k(\hs(\tau),\rev{x^{(k)}}(\tau)),
\end{equation}
the active-set form of~\eqref{eq:full-output}. Deleting an active slot is
$U_t\leftarrow U_t\setminus\{k\}$, an $\bigoh(1)$ operation that leaves every retained output unchanged (Theorem~\ref{thm:exact}). The guarantee holds whenever the segment was isolated before the
backbone absorbed it, regardless of when it was bound, and the post-deletion model depends
on the segment-to-slot assignment, independent of arrival order.

\smallskip\noindent\textbf{Bounded capacity and rebaseline.} The pool size $K$ is the
deletion capacity. At most $K$ segments are independently exactly deletable. Exact
$\bigoh(1)$ deletion requires a segment to have left the shared backbone's retain outputs
unchanged (Appendix~\ref{app:online}). Long-term learning advances the backbone through an
explicit background \emph{rebaseline}. A new generation $\ths^{(g+1)}$ is trained on the
buffered ordinary data and any committed segments. The still active deletion-risky slots are
refit against it, and service switches atomically. Rebaseline frees capacity and is a
deliberate retraining event, so a segment committed into the backbone forfeits its
$\bigoh(1)$ exact deletion. Within a generation, coarsening recovers capacity at lower
cost, several segments sharing one slot in exchange for granularity. Algorithm~\ref{alg:gen} \rev{in Appendix~\ref{app:service}} states
the service loop. We validate online designation and the capacity tradeoff empirically in
\rev{Appendix~\ref{app:online}}.

\section{Evaluation}
\label{sec:evaluation}

We evaluate \sys\ on privacy deletion and data correction. We study deletion efficiency against retrospective baselines (\S\ref{sec:eval-exact}), forgetting under standard and construction-aware attacks (\S\ref{sec:eval-forget},~\ref{sec:eval-adaptive}), utility recovery (\S\ref{sec:eval-utility}), and the utility cost and granularity of the design (\S\ref{sec:eval-tax}).

\subsection{Experimental Settings}
\smallskip\noindent\textbf{Datasets.} We use six datasets from six domains, one
per-timestep classification and five multi-step forecasting, so a deleted segment
propagates through dynamics of differing dimension and character.
\emph{Human Activity}~\cite{rubanova2019latentode} is the UCI seven-way activity classification
from wearable sensors, length $200$ with $12$ features. \emph{Hopper}~\cite{todorov2012mujoco}
is MuJoCo locomotion forecasting, an eleven-dimensional state over length $100$.
\emph{Lorenz}~\cite{lorenz1963} is the chaotic three-dimensional attractor
integrated with RK4, length $110$. \emph{Jena Climate}~\cite{wu2021autoformer} is
weather forecasting from the Max Planck climate record, eight hourly sensor channels
over length $110$. \emph{S\&P\,500 Sectors}~\cite{yahoofinance} is the log realized
volatility of the nine \mbox{S\&P\,500} sector exchange-traded funds, a
nine-dimensional series over length $110$. \emph{SWaT}~\cite{goh2016swat} is the
Secure Water Treatment testbed, a real six-stage water-treatment plant, $25$
continuous sensor channels over length $64$. The five forecasting tasks predict
$H=10$ steps ahead and improve on a frozen-state baseline. \rev{Inputs are z-normalized per
channel with statistics computed once on the training split, and each model and its
deletion oracle share these fixed statistics.}

\smallskip
\noindent\textbf{Model.} We use \textsc{Ltc}~\cite{hasani2021ltc} as the main backbone, with a width-$16$ keyed fast block per deletable unit and explicit Euler integration. The slow-backbone width is $96$ for Human Activity and $64$ for forecasting, and $96$ for all matched method comparisons. We also evaluate Neural-ODE~\cite{chen2018neuralode} and \textsc{CfC}~\cite{hasani2022cfc} backbones in Tables~\ref{tab:meth-all} and~\ref{tab:cov-all}. An unconstrained model with the same backbone width is the utility baseline.

\smallskip\noindent\textbf{Canary setup and evaluation metrics.} We inject a Secret-Sharer canary~\cite{carlini2019secret} into each deletable unit to measure forgetting. The canary is a contiguous window $[a,b)$ assigned a planted secret $s$, an absent class label for Human Activity and a constant target ($s=6$ for storage and $s=-6$ for update, in normalized units) for forecasting. 

We evaluate three metrics:
\begin{packeditemize}
\item \textit{Reproduction error.} We measure how well the model reproduces the planted secret using
\begin{equation}
\label{eq:rerr}
r(s) = \frac{1}{b-a}\sum_{t=a}^{b-1}
\begin{cases}
1 - p_t(s) & \text{(classification)},\\[2pt]
\frac{1}{d}\sum_{j=1}^{d}\lvert \hat y_{t,j} - s\rvert & \text{(forecasting)}.
\end{cases}
\end{equation}
Lower $r(s)$ indicates stronger reproduction. We report \emph{Stored} before deletion, \emph{Deleted} after removing the keyed block, and \emph{Updated} after fitting the block to a corrected secret $s'$. The \emph{forget} column in Table~\ref{tab:meth-all} reports the post-deletion value of $r(s)$, so larger is better.
\item \textit{Retained utility.} We measure task performance on the held-out retain set using per-timestep accuracy for Human Activity and forecast error. We also report the retain-output change $\Delta$, where $\Delta=0$ indicates exact retain preservation.
\item \textit{Membership AUC.} We measure whether the deleted unit remains distinguishable as a training member. An AUC near $0.5$ indicates chance-level membership inference.
\end{packeditemize}

\smallskip\noindent\textbf{Membership attacks.}
Table~\ref{tab:cov-all} uses eight candidate
pairs matched on marker feature. An unbiased random bit selects one fitted member per pair,
and all selected blocks are purged before querying. We repeat $32$ assignments.
Yeom's score~\cite{yeom2018privacy} is negative cross-entropy or MSE.
LiRA~\cite{carlini2022lira} uses candidate-specific means and global variances from
six independent reference backbones, and RMIA~\cite{zarifzadeh2024rmia} uses its
population likelihood ratio with eight separate never-fitted samples. We use no
variance floor. We report AUC before and after deletion, with empirical central
$95\%$ intervals over the randomized assignments.

\subsection{Exact Deletion against Retrospective Unlearning}
\label{sec:eval-exact}
On every domain, deleting a unit's fast block leaves all retained outputs
bit-identical ($\Delta=0$), exact in exact arithmetic under the block-triangular split and
output-keying (Theorem~\ref{thm:exact}) and observed bit-for-bit in our
implementation. Given a requested unit's direct slot key, deleting one block performs
$\bigoh(P_f)$ parameter writes for a block of $P_f$ parameters. Deleting the $K=8$
targets used in Table~\ref{tab:meth-all} performs $\bigoh(KP_f)$ writes. Thus the
operation is $\bigoh(1)$ with respect to dataset size $N$ for fixed $K$ and block
shape, whereas retraining is $\bigoh(N)$. The slow/fast partition and slot binding
are provisioned before deletion, so the timed operation performs no state discovery.
It includes direct keyed-slot lookup, parameter traversal, and zeroing, and excludes
metric evaluation and optional checkpoint serialization for every method. Across the
$18$ architecture--dataset configurations, deleting all eight blocks takes
\rev{$29.3$--$93.9\,\mu$s (within-run p95 $75.0$--$1101.2\,\mu$s)}, against
\rev{$53.32$--$999.53$\,s} for retraining, a \rev{$7.45\times10^5$--$1.31\times10^7$} speedup.

Table~\ref{tab:meth-all} compares \sys\ against five retrospective baselines, a retrain oracle,
gradient ascent, fine-tuning, an influence-function Newton step
(NGS)~\cite{guo2020certified,sekhari2021remember} and SCRUB~\cite{kurmanji2023scrub}, on all
three CT backbones and six domains at a canonical mid, medium segment. The obstruction
(\S\ref{sec:obstruction}) predicts no \rev{local} retrospective edit removes the target while preserving the
retained behavior, and reading \emph{forget} against \emph{$\Delta$util} confirms this. The
cheap baselines that match \sys\ on forgetting reach it by collapsing utility, gradient ascent
\rev{losing $0.06$ to $1.23$ in \emph{$\Delta$util}, while fine-tuning and influence/NGS preserve
utility but under-forget.} The retrain oracle both forgets and preserves, at $\bigoh(N)$ cost
of tens to hundreds of seconds. Across every architecture--dataset configuration, \sys\ stays within
\rev{$\pm 0.034$} of the same-cell \emph{pre-unlearn} retained-utility reference while forgetting, at
$\bigoh(1)$ cost. No retrospective \rev{edit} preserves its paired retained outputs
bit-identically ($\Delta=0$). \rev{A $200$-step projected-editing baseline that holds sampled retained outputs fixed to first
order reaches retrain-level forgetting with preserved utility in $4$ of $9$ runs at its best step
size, at $13$--$44\times$ the cost of a retrain (Appendix~\ref{app:projected}).}

\begin{table*}[t]\centering
\caption{Method comparison across continuous-time backbones and datasets.}
\label{tab:meth-all}
\begin{threeparttable}
\footnotesize\setlength{\tabcolsep}{3pt}
\resizebox{\textwidth}{!}{%
\begin{tabular}{cl|cccc|cccc|cccc}
\toprule
\multirow[c]{2}{*}{\textbf{Data}} & \multirow[c]{2}{*}{\textbf{Method}} & \multicolumn{4}{c|}{\textbf{\textsc{Ltc}}} & \multicolumn{4}{c|}{\textbf{Neural-ODE}} & \multicolumn{4}{c}{\textbf{\textsc{CfC}}} \\
\cmidrule(lr){3-6}\cmidrule(lr){7-10}\cmidrule(lr){11-14}
 & & retain util & $\Delta$util & forget\,$\uparrow$ & cost\,(s)\,$\downarrow$ & retain util & $\Delta$util & forget\,$\uparrow$ & cost\,(s)\,$\downarrow$ & retain util & $\Delta$util & forget\,$\uparrow$ & cost\,(s)\,$\downarrow$ \\
\midrule
\rowcolor{orange!25}\multicolumn{14}{c}{\textbf{Classification} \quad(\emph{retain util} $=$ accuracy, $\uparrow$)} \\
\midrule
\multirow[c]{7}{*}{HA} & pre-unlearn & $0.781{\pm}0.021$ & --- & $0.705{\pm}0.083$ & --- & $0.837{\pm}0.019$ & --- & $0.198{\pm}0.030$ & --- & $0.811{\pm}0.022$ & --- & $0.217{\pm}0.041$ & --- \\
 & Retrain (oracle) & $0.792{\pm}0.022$ & $+0.01$ & $0.979{\pm}0.023$ & \rev{$246.23$} & $0.835{\pm}0.020$ & $0.00$ & $0.996{\pm}0.002$ & \rev{$217.87$} & $0.817{\pm}0.027$ & $+0.01$ & $0.981{\pm}0.012$ & \rev{$58.29$} \\
 & Gradient ascent & $0.368{\pm}0.046$ & $-0.41$ & $1.000{\pm}0.000$ & \rev{$27.64$} & $0.401{\pm}0.097$ & $-0.44$ & $0.891{\pm}0.118$ & \rev{$2.13$} & $0.403{\pm}0.036$ & $-0.41$ & $0.936{\pm}0.066$ & \rev{$2.52$} \\
 & Fine-tune & $0.807{\pm}0.022$ & $+0.03$ & $0.876{\pm}0.039$ & \rev{$42.87$} & $0.835{\pm}0.008$ & $0.00$ & $0.476{\pm}0.082$ & \rev{$35.07$} & $0.810{\pm}0.045$ & $0.00$ & $0.489{\pm}0.085$ & \rev{$12.78$} \\
 & Influence/NGS & \rev{$0.782{\pm}0.018$} & \rev{$0.00$} & \rev{$0.774{\pm}0.070$} & \rev{$29.24$} & \rev{$0.837{\pm}0.019$} & \rev{$0.00$} & \rev{$0.200{\pm}0.031$} & \rev{$13.94$} & \rev{$0.811{\pm}0.022$} & \rev{$0.00$} & \rev{$0.218{\pm}0.042$} & \rev{$5.81$} \\
 & SCRUB & $0.710{\pm}0.018$ & $-0.07$ & $0.915{\pm}0.112$ & \rev{$33.26$} & $0.444{\pm}0.067$ & $-0.39$ & $0.993{\pm}0.012$ & \rev{$17.06$} & $0.581{\pm}0.114$ & $-0.23$ & $0.918{\pm}0.071$ & \rev{$10.10$} \\
\rowcolor{takeawayblue!60} & \textbf{\sys} & $0.791{\pm}0.014$ & $+0.01$ & $0.958{\pm}0.059$ & \rev{$9.39{\times}10^{-5}$} & $0.837{\pm}0.032$ & $0.00$ & $0.949{\pm}0.050$ & \rev{$6.73{\times}10^{-5}$} & $0.845{\pm}0.028$ & $+0.03$ & $0.937{\pm}0.027$ & \rev{$7.82{\times}10^{-5}$} \\
\midrule
\rowcolor{orange!25}\multicolumn{14}{c}{\textbf{Forecasting} \quad(\emph{retain util} $=$ forecast error, $\downarrow$)} \\
\midrule
\multirow[c]{7}{*}{Hopper} & pre-unlearn & $0.124{\pm}0.007$ & --- & $1.125{\pm}0.107$ & --- & $0.113{\pm}0.006$ & --- & $0.334{\pm}0.027$ & --- & $0.114{\pm}0.007$ & --- & $0.571{\pm}0.019$ & --- \\
 & Retrain (oracle) & $0.121{\pm}0.006$ & $0.00$ & $5.722{\pm}0.136$ & \rev{$227.90$} & $0.109{\pm}0.006$ & $0.00$ & $5.594{\pm}0.117$ & \rev{$181.23$} & $0.112{\pm}0.005$ & $0.00$ & $5.468{\pm}0.128$ & \rev{$66.79$} \\
 & Gradient ascent & $0.365{\pm}0.015$ & $-0.24$ & $1.735{\pm}0.092$ & \rev{$3.25$} & $0.187{\pm}0.103$ & $-0.07$ & $2.711{\pm}1.816$ & \rev{$0.37$} & $0.259{\pm}0.010$ & $-0.15$ & $2.629{\pm}0.556$ & \rev{$0.20$} \\
 & Fine-tune & $0.119{\pm}0.006$ & $+0.01$ & $1.934{\pm}0.268$ & \rev{$58.79$} & $0.111{\pm}0.006$ & $0.00$ & $3.338{\pm}0.209$ & \rev{$41.47$} & $0.113{\pm}0.006$ & $0.00$ & $2.108{\pm}0.242$ & \rev{$16.24$} \\
 & Influence/NGS & \rev{$0.124{\pm}0.007$} & \rev{$0.00$} & \rev{$1.181{\pm}0.116$} & \rev{$23.02$} & \rev{$0.113{\pm}0.006$} & \rev{$0.00$} & \rev{$0.485{\pm}0.151$} & \rev{$8.19$} & \rev{$0.114{\pm}0.007$} & \rev{$0.00$} & \rev{$0.583{\pm}0.036$} & \rev{$4.82$} \\
 & SCRUB & $0.352{\pm}0.009$ & $-0.23$ & $5.277{\pm}0.119$ & \rev{$16.18$} & $0.299{\pm}0.141$ & $-0.19$ & $4.874{\pm}3.846$ & \rev{$3.08$} & $0.415{\pm}0.028$ & $-0.30$ & $5.189{\pm}2.398$ & \rev{$1.41$} \\
\rowcolor{takeawayblue!60} & \textbf{\sys} & $0.120{\pm}0.007$ & $0.00$ & $6.031{\pm}0.004$ & \rev{$5.24{\times}10^{-5}$} & $0.110{\pm}0.006$ & $0.00$ & $6.117{\pm}0.011$ & \rev{$6.19{\times}10^{-5}$} & $0.111{\pm}0.006$ & $0.00$ & $6.147{\pm}0.026$ & \rev{$7.92{\times}10^{-5}$} \\
\cmidrule(lr){1-2}\cmidrule(lr){3-6}\cmidrule(lr){7-10}\cmidrule(lr){11-14}
\multirow[c]{7}{*}{SWaT} & pre-unlearn & \rev{$0.037{\pm}0.004$} & --- & \rev{$0.568{\pm}0.030$} & --- & \rev{$0.036{\pm}0.004$} & --- & \rev{$0.236{\pm}0.021$} & --- & \rev{$0.036{\pm}0.003$} & --- & \rev{$0.371{\pm}0.005$} & --- \\
 & Retrain (oracle) & \rev{$0.037{\pm}0.004$} & $0.00$ & \rev{$5.876{\pm}0.016$} & \rev{$999.53$} & \rev{$0.037{\pm}0.005$} & $0.00$ & \rev{$5.876{\pm}0.071$} & \rev{$821.28$} & \rev{$0.037{\pm}0.004$} & $0.00$ & \rev{$5.847{\pm}0.025$} & \rev{$267.10$} \\
 & Gradient ascent & \rev{$0.093{\pm}0.004$} & $-0.06$ & \rev{$0.873{\pm}0.027$} & \rev{$0.66$} & \rev{$0.232{\pm}0.271$} & $-0.20$ & \rev{$4.314{\pm}1.827$} & \rev{$0.92$} & \rev{$0.094{\pm}0.007$} & $-0.06$ & \rev{$4.199{\pm}0.594$} & \rev{$0.32$} \\
 & Fine-tune & \rev{$0.037{\pm}0.004$} & $0.00$ & \rev{$2.009{\pm}0.362$} & \rev{$230.07$} & \rev{$0.036{\pm}0.005$} & $0.00$ & \rev{$1.784{\pm}0.214$} & \rev{$199.35$} & \rev{$0.036{\pm}0.004$} & $0.00$ & \rev{$2.221{\pm}0.149$} & \rev{$55.75$} \\
 & Influence/NGS & \rev{$0.037{\pm}0.004$} & \rev{$0.00$} & \rev{$0.576{\pm}0.033$} & \rev{$8.91$} & \rev{$0.036{\pm}0.004$} & \rev{$0.00$} & \rev{$0.238{\pm}0.023$} & \rev{$2.88$} & \rev{$0.036{\pm}0.003$} & \rev{$0.00$} & \rev{$0.372{\pm}0.004$} & \rev{$1.29$} \\
 & SCRUB & \rev{$0.132{\pm}0.009$} & $-0.09$ & \rev{$0.873{\pm}0.157$} & \rev{$2.61$} & \rev{$0.083{\pm}0.035$} & $-0.05$ & \rev{$4.131{\pm}2.799$} & \rev{$2.23$} & \rev{$0.084{\pm}0.030$} & $-0.05$ & \rev{$3.070{\pm}3.130$} & \rev{$0.70$} \\
\rowcolor{takeawayblue!60} & \textbf{\sys} & \rev{$0.037{\pm}0.004$} & $0.00$ & \rev{$5.975{\pm}0.004$} & \rev{$9.19{\times}10^{-5}$} & \rev{$0.037{\pm}0.004$} & $0.00$ & \rev{$5.995{\pm}0.016$} & \rev{$6.26{\times}10^{-5}$} & $0.037{\pm}0.004$ & $0.00$ & \rev{$5.979{\pm}0.015$} & \rev{$4.02{\times}10^{-5}$} \\
\cmidrule(lr){1-2}\cmidrule(lr){3-6}\cmidrule(lr){7-10}\cmidrule(lr){11-14}
\multirow[c]{7}{*}{Lorenz} & pre-unlearn & $0.192{\pm}0.007$ & --- & $1.966{\pm}0.375$ & --- & $0.177{\pm}0.014$ & --- & $0.551{\pm}0.040$ & --- & $0.167{\pm}0.006$ & --- & $0.740{\pm}0.070$ & --- \\
 & Retrain (oracle) & $0.182{\pm}0.006$ & $+0.01$ & $5.610{\pm}0.086$ & \rev{$268.16$} & $0.171{\pm}0.008$ & $+0.01$ & $5.968{\pm}0.057$ & \rev{$221.83$} & $0.165{\pm}0.006$ & $0.00$ & $6.086{\pm}0.050$ & \rev{$64.55$} \\
 & Gradient ascent & $0.547{\pm}0.025$ & \rev{$-0.35$} & $2.540{\pm}0.333$ & \rev{$1.98$} & $0.322{\pm}0.139$ & \rev{$-0.14$} & $1.087{\pm}0.600$ & \rev{$0.28$} & $0.369{\pm}0.096$ & $-0.20$ & $2.005{\pm}0.885$ & \rev{$0.21$} \\
 & Fine-tune & $0.182{\pm}0.007$ & $+0.01$ & $3.300{\pm}0.187$ & \rev{$67.68$} & $0.170{\pm}0.007$ & $+0.01$ & $2.348{\pm}0.165$ & \rev{$51.09$} & $0.165{\pm}0.010$ & $0.00$ & $2.205{\pm}0.284$ & \rev{$18.18$} \\
 & Influence/NGS & \rev{$0.191{\pm}0.006$} & \rev{$0.00$} & \rev{$2.284{\pm}0.387$} & \rev{$26.67$} & \rev{$0.177{\pm}0.013$} & \rev{$0.00$} & \rev{$0.556{\pm}0.041$} & \rev{$9.64$} & \rev{$0.167{\pm}0.006$} & \rev{$0.00$} & \rev{$0.748{\pm}0.071$} & \rev{$5.01$} \\
 & SCRUB & $0.332{\pm}0.003$ & $-0.14$ & $4.373{\pm}0.121$ & \rev{$16.00$} & $0.389{\pm}0.052$ & $-0.21$ & $0.581{\pm}0.037$ & \rev{$0.92$} & $0.267{\pm}0.036$ & $-0.10$ & $0.745{\pm}0.118$ & \rev{$0.38$} \\
\rowcolor{takeawayblue!60} & \textbf{\sys} & $0.182{\pm}0.005$ & $+0.01$ & $6.531{\pm}0.063$ & \rev{$8.72{\times}10^{-5}$} & $0.180{\pm}0.014$ & $0.00$ & $6.439{\pm}0.237$ & \rev{$4.92{\times}10^{-5}$} & $0.163{\pm}0.006$ & $0.00$ & $6.402{\pm}0.269$ & \rev{$6.55{\times}10^{-5}$} \\
\cmidrule(lr){1-2}\cmidrule(lr){3-6}\cmidrule(lr){7-10}\cmidrule(lr){11-14}
\multirow[c]{7}{*}{Jena Climate} & pre-unlearn & $0.287{\pm}0.010$ & --- & $1.530{\pm}0.461$ & --- & $0.163{\pm}0.007$ & --- & $0.469{\pm}0.039$ & --- & $0.155{\pm}0.007$ & --- & $0.744{\pm}0.034$ & --- \\
 & Retrain (oracle) & $0.285{\pm}0.010$ & $0.00$ & $5.384{\pm}0.037$ & \rev{$252.11$} & $0.158{\pm}0.006$ & $+0.01$ & $5.408{\pm}0.086$ & \rev{$219.10$} & $0.152{\pm}0.006$ & $0.00$ & $5.375{\pm}0.091$ & \rev{$60.14$} \\
 & Gradient ascent & $0.828{\pm}0.056$ & $-0.54$ & $3.786{\pm}0.690$ & \rev{$8.26$} & $0.374{\pm}0.097$ & $-0.21$ & $2.848{\pm}1.302$ & \rev{$0.51$} & $0.415{\pm}0.056$ & $-0.26$ & $2.110{\pm}0.398$ & \rev{$0.17$} \\
 & Fine-tune & $0.283{\pm}0.010$ & $0.00$ & $3.449{\pm}0.493$ & \rev{$68.63$} & $0.159{\pm}0.004$ & $0.00$ & $2.861{\pm}0.330$ & \rev{$53.44$} & $0.152{\pm}0.004$ & $0.00$ & $1.785{\pm}0.075$ & \rev{$13.21$} \\
 & Influence/NGS & \rev{$0.287{\pm}0.010$} & \rev{$0.00$} & \rev{$1.630{\pm}0.498$} & \rev{$15.85$} & \rev{$0.163{\pm}0.007$} & \rev{$0.00$} & \rev{$0.475{\pm}0.040$} & \rev{$14.63$} & \rev{$0.155{\pm}0.007$} & \rev{$0.00$} & \rev{$0.765{\pm}0.051$} & \rev{$5.95$} \\
 & SCRUB & $0.500{\pm}0.029$ & $-0.21$ & $5.007{\pm}0.192$ & \rev{$15.19$} & $0.475{\pm}0.195$ & $-0.31$ & $4.473{\pm}3.476$ & \rev{$4.00$} & $0.540{\pm}0.064$ & $-0.38$ & $3.060{\pm}2.960$ & \rev{$0.88$} \\
\rowcolor{takeawayblue!60} & \textbf{\sys} & $0.284{\pm}0.010$ & $0.00$ & $6.003{\pm}0.004$ & \rev{$7.20{\times}10^{-5}$} & $0.160{\pm}0.006$ & $0.00$ & $5.998{\pm}0.009$ & \rev{$6.45{\times}10^{-5}$} & $0.152{\pm}0.008$ & $0.00$ & $5.997{\pm}0.013$ & \rev{$4.92{\times}10^{-5}$} \\
\cmidrule(lr){1-2}\cmidrule(lr){3-6}\cmidrule(lr){7-10}\cmidrule(lr){11-14}
\multirow[c]{7}{*}{\makecell{S\&P 500\\Sectors}} & pre-unlearn & $0.636{\pm}0.012$ & --- & $1.512{\pm}0.542$ & --- & $0.470{\pm}0.009$ & --- & $0.735{\pm}0.032$ & --- & $0.435{\pm}0.002$ & --- & $1.114{\pm}0.044$ & --- \\
 & Retrain (oracle) & $0.635{\pm}0.014$ & $0.00$ & $5.244{\pm}0.327$ & \rev{$284.56$} & $0.477{\pm}0.010$ & $-0.01$ & $5.556{\pm}0.209$ & \rev{$252.17$} & $0.420{\pm}0.007$ & $+0.02$ & $5.478{\pm}0.240$ & \rev{$53.32$} \\
 & Gradient ascent & $1.863{\pm}0.110$ & $-1.23$ & $4.600{\pm}0.417$ & \rev{$4.88$} & $1.251{\pm}0.144$ & $-0.78$ & $3.586{\pm}1.848$ & \rev{$0.78$} & $0.866{\pm}0.074$ & $-0.43$ & $1.881{\pm}0.188$ & \rev{$0.10$} \\
 & Fine-tune & $0.626{\pm}0.012$ & $+0.01$ & $2.256{\pm}0.530$ & \rev{$67.99$} & $0.441{\pm}0.007$ & $+0.03$ & $1.774{\pm}0.290$ & \rev{$54.65$} & $0.409{\pm}0.005$ & $+0.03$ & $1.412{\pm}0.046$ & \rev{$13.21$} \\
 & Influence/NGS & \rev{$0.636{\pm}0.012$} & \rev{$0.00$} & \rev{$1.614{\pm}0.576$} & \rev{$16.84$} & \rev{$0.470{\pm}0.009$} & \rev{$0.00$} & \rev{$0.744{\pm}0.040$} & \rev{$10.73$} & \rev{$0.435{\pm}0.002$} & \rev{$0.00$} & \rev{$1.120{\pm}0.041$} & \rev{$6.08$} \\
 & SCRUB & $1.830{\pm}0.870$ & $-1.19$ & $2.627{\pm}2.121$ & \rev{$16.38$} & $1.249{\pm}0.450$ & $-0.78$ & $4.317{\pm}3.144$ & \rev{$2.92$} & $0.665{\pm}0.059$ & $-0.23$ & $1.119{\pm}0.071$ & \rev{$0.23$} \\
\rowcolor{takeawayblue!60} & \textbf{\sys} & $0.632{\pm}0.011$ & $0.00$ & $6.152{\pm}0.166$ & \rev{$7.69{\times}10^{-5}$} & $0.491{\pm}0.020$ & $-0.02$ & $6.088{\pm}0.369$ & \rev{$7.74{\times}10^{-5}$} & $0.421{\pm}0.009$ & $+0.01$ & $6.152{\pm}0.318$ & $2.93{\times}10^{-5}$ \\
\bottomrule
\end{tabular}}
\tpnw{\textwidth}
\begin{tablenotes}[flushleft]
\scriptsize
\item[] The canonical setting uses a middle, medium-sized segment. Utility and forgetting are mean$\pm$standard deviation over three seeds, and cost is mean in-memory wall-clock unlearning time. \rev{For \sys, each seed contributes its median over $1{,}000$ deletions.} Retain utility is accuracy for classification and forecast error for forecasting, and higher forgetting is better. Dashes denote inapplicable pre-unlearning values. \rev{Two influence/NGS runs did not converge and leave the model unedited.}
\end{tablenotes}
\end{threeparttable}
\end{table*}

\subsection{Forgetting and Membership Coverage}
\label{sec:eval-forget}
We measure whether the injected canary, which the model memorizes before
deletion, remains afterwards. On Human Activity the canary's reproduction error
($1-\Pr(\text{secret})$) rises from $0.029$ when memorized to $0.973$ after
deletion, past the $0.857$ chance level of a seven-way label. On the five
forecasting domains the reproduction error rises on all five, for instance from $0.26$ to $5.49$ (Hopper),
from $0.25$ to $5.70$ (Lorenz), and from $0.21$ to $5.38$ (Jena Climate). The direct forget signal is
unambiguous in all six domains.

Before deletion, Yeom and LiRA achieve AUC $1.000$ in all $162$ attack configurations,
and RMIA averages $0.980$ (cell range $0.748$--$1.000$), so all three attacks
have membership signal before deletion.
After deletion, the cell means are $0.439$--$0.558$ for Yeom,
$0.440$--$0.561$ for LiRA, and $0.446$--$0.560$ for RMIA. The corresponding
overall means are $0.504$, $0.505$, and $0.504$. Every one of the $486$
empirical central $95\%$ intervals contains $0.5$. Thus all three
attacks return to chance after deletion throughout the coverage grid.

\smallskip\noindent\textbf{Deleting a real withdrawn subject.} We delete a real recorded
subject whose windows carry only their own activity. Reconstructing Human Activity at the
granularity of its five recorded people~\cite{rubanova2019latentode}, we take one subject's
windows as the deletable unit and score membership by the model's confidence on each
window's true labels. The real subject is detectable before deletion at AUC $0.926$, the
ecological counterpart of the canary's worst-case $1.000$. Deleting four of the
subject's nine keyed windows \rev{lowers the mean confidence on their true labels from $0.695$ to $0.090$
and their AUC to $0.333$}, while the five
kept windows remain detectable at AUC $0.933$ and every other subject stays
bit-identical ($\Delta=0$). Thus deletion also operates on a target drawn from the
recorded data itself.

Coverage is uniform across segment position and size, all six domains, and the
\textsc{Ltc}, Neural-ODE, and \textsc{CfC} backbones. Every cell shows memorization,
granular deletion and update, and exact retain preservation.
Table~\ref{tab:cov-all} reports the complete Dataset/Position/Window and
Str./Del./Upd. coverage grid together with all three post-deletion AUC columns.
Each displayed AUC averages the $32$ games across that position's three sizes
($96$ games) and is reported to three decimals. The artifact contains every
per-size interval.
\begin{table*}[!t]\centering
\caption{Deletion, update, and membership-inference coverage of \sys.}
\label{tab:cov-all}
\begin{threeparttable}
\footnotesize\setlength{\tabcolsep}{3pt}\renewcommand{\arraystretch}{0.8}
\resizebox{\textwidth}{!}{%
\begin{tabular}{ccc|cccccc|cccccc|cccccc}
\toprule
\multirow[c]{2}{*}{\textbf{Dataset}} & \multirow[c]{2}{*}{\textbf{Position}} & \multirow[c]{2}{*}{\textbf{Window\,(\%)}} & \multicolumn{6}{c|}{\textbf{\textsc{Ltc}}} & \multicolumn{6}{c|}{\textbf{Neural-ODE}} & \multicolumn{6}{c}{\textbf{\textsc{CfC}}} \\
\cmidrule(lr){4-9}\cmidrule(lr){10-15}\cmidrule(lr){16-21}
 & & & Str.\,$\downarrow$ & Del.\,$\uparrow$ & Upd.\,$\downarrow$ & Yeom & LiRA & RMIA & Str.\,$\downarrow$ & Del.\,$\uparrow$ & Upd.\,$\downarrow$ & Yeom & LiRA & RMIA & Str.\,$\downarrow$ & Del.\,$\uparrow$ & Upd.\,$\downarrow$ & Yeom & LiRA & RMIA \\
\midrule
\rowcolor{orange!25}\multicolumn{21}{c}{\textbf{Classification}} \\
\midrule
\multirow[c]{9}{*}{HA} & \multirow[c]{3}{*}{front} & $10$--$15$ & $0.033$ & $0.996$ & $0.022$ & \multirow[c]{3}{*}{$0.507$} & \multirow[c]{3}{*}{$0.509$} & \multirow[c]{3}{*}{$0.503$} & $0.000$ & $0.997$ & $0.000$ & \multirow[c]{3}{*}{$0.484$} & \multirow[c]{3}{*}{$0.482$} & \multirow[c]{3}{*}{$0.479$} & $0.034$ & $0.999$ & $0.023$ & \multirow[c]{3}{*}{$0.482$} & \multirow[c]{3}{*}{$0.483$} & \multirow[c]{3}{*}{$0.486$} \\
 & & $10$--$30$ & $0.031$ & $0.989$ & $0.018$ &  &  &  & $0.000$ & $0.999$ & $0.001$ &  &  &  & $0.035$ & $0.997$ & $0.017$ &  &  &  \\
 & & $10$--$50$ & $0.036$ & $0.993$ & $0.019$ &  &  &  & $0.000$ & $0.999$ & $0.000$ &  &  &  & $0.036$ & $0.996$ & $0.022$ &  &  &  \\
\cmidrule(lr){2-21}
 & \multirow[c]{3}{*}{mid} & $45$--$50$ & $0.032$ & $0.981$ & $0.028$ & \multirow[c]{3}{*}{$0.502$} & \multirow[c]{3}{*}{$0.495$} & \multirow[c]{3}{*}{$0.497$} & $0.001$ & $0.998$ & $0.000$ & \multirow[c]{3}{*}{$0.497$} & \multirow[c]{3}{*}{$0.500$} & \multirow[c]{3}{*}{$0.505$} & $0.026$ & $0.997$ & $0.028$ & \multirow[c]{3}{*}{$0.504$} & \multirow[c]{3}{*}{$0.507$} & \multirow[c]{3}{*}{$0.507$} \\
 & & $45$--$65$ & $0.029$ & $0.973$ & $0.034$ &  &  &  & $0.001$ & $0.994$ & $0.000$ &  &  &  & $0.022$ & $0.957$ & $0.030$ &  &  &  \\
 & & $45$--$85$ & $0.029$ & $0.931$ & $0.033$ &  &  &  & $0.001$ & $0.988$ & $0.000$ &  &  &  & $0.019$ & $0.866$ & $0.025$ &  &  &  \\
\cmidrule(lr){2-21}
 & \multirow[c]{3}{*}{back} & $72$--$77$ & $0.028$ & $0.970$ & $0.031$ & \multirow[c]{3}{*}{$0.481$} & \multirow[c]{3}{*}{$0.486$} & \multirow[c]{3}{*}{$0.482$} & $0.001$ & $0.990$ & $0.000$ & \multirow[c]{3}{*}{$0.471$} & \multirow[c]{3}{*}{$0.477$} & \multirow[c]{3}{*}{$0.476$} & $0.026$ & $0.970$ & $0.028$ & \multirow[c]{3}{*}{$0.486$} & \multirow[c]{3}{*}{$0.505$} & \multirow[c]{3}{*}{$0.494$} \\
 & & $72$--$92$ & $0.033$ & $0.998$ & $0.033$ &  &  &  & $0.001$ & $0.995$ & $0.000$ &  &  &  & $0.025$ & $0.956$ & $0.034$ &  &  &  \\
 & & $60$--$100$ & $0.030$ & $0.993$ & $0.032$ &  &  &  & $0.001$ & $0.991$ & $0.000$ &  &  &  & $0.022$ & $0.953$ & $0.029$ &  &  &  \\
\midrule
\rowcolor{orange!25}\multicolumn{21}{c}{\textbf{Forecasting}} \\
\midrule
\multirow[c]{9}{*}{Hopper} & \multirow[c]{3}{*}{front} & $10$--$15$ & $0.215$ & $5.229$ & $0.372$ & \multirow[c]{3}{*}{$0.500$} & \multirow[c]{3}{*}{$0.500$} & \multirow[c]{3}{*}{$0.497$} & $0.151$ & $5.298$ & $0.151$ & \multirow[c]{3}{*}{$0.510$} & \multirow[c]{3}{*}{$0.510$} & \multirow[c]{3}{*}{$0.505$} & $0.159$ & $5.330$ & $0.254$ & \multirow[c]{3}{*}{$0.505$} & \multirow[c]{3}{*}{$0.507$} & \multirow[c]{3}{*}{$0.509$} \\
 & & $10$--$30$ & $0.226$ & $5.270$ & $0.397$ &  &  &  & $0.153$ & $5.439$ & $0.152$ &  &  &  & $0.183$ & $5.268$ & $0.301$ &  &  &  \\
 & & $10$--$50$ & $0.252$ & $5.322$ & $0.400$ &  &  &  & $0.156$ & $5.497$ & $0.157$ &  &  &  & $0.187$ & $5.277$ & $0.288$ &  &  &  \\
\cmidrule(lr){2-21}
 & \multirow[c]{3}{*}{mid} & $45$--$50$ & $0.218$ & $5.427$ & $0.365$ & \multirow[c]{3}{*}{$0.526$} & \multirow[c]{3}{*}{$0.526$} & \multirow[c]{3}{*}{$0.517$} & $0.160$ & $5.527$ & $0.160$ & \multirow[c]{3}{*}{$0.526$} & \multirow[c]{3}{*}{$0.526$} & \multirow[c]{3}{*}{$0.515$} & $0.176$ & $5.481$ & $0.231$ & \multirow[c]{3}{*}{$0.525$} & \multirow[c]{3}{*}{$0.525$} & \multirow[c]{3}{*}{$0.534$} \\
 & & $45$--$65$ & $0.259$ & $5.494$ & $0.358$ &  &  &  & $0.137$ & $5.617$ & $0.139$ &  &  &  & $0.168$ & $5.471$ & $0.268$ &  &  &  \\
 & & $45$--$85$ & $0.342$ & $5.661$ & $0.420$ &  &  &  & $0.217$ & $5.765$ & $0.221$ &  &  &  & $0.246$ & $5.608$ & $0.318$ &  &  &  \\
\cmidrule(lr){2-21}
 & \multirow[c]{3}{*}{back} & $72$--$77$ & $0.257$ & $5.806$ & $0.339$ & \multirow[c]{3}{*}{$0.508$} & \multirow[c]{3}{*}{$0.509$} & \multirow[c]{3}{*}{$0.501$} & $0.153$ & $5.878$ & $0.157$ & \multirow[c]{3}{*}{$0.504$} & \multirow[c]{3}{*}{$0.505$} & \multirow[c]{3}{*}{$0.500$} & $0.194$ & $5.788$ & $0.234$ & \multirow[c]{3}{*}{$0.506$} & \multirow[c]{3}{*}{$0.506$} & \multirow[c]{3}{*}{$0.509$} \\
 & & $72$--$92$ & $0.345$ & $5.983$ & $0.361$ &  &  &  & $0.173$ & $6.025$ & $0.191$ &  &  &  & $0.220$ & $5.883$ & $0.271$ &  &  &  \\
 & & $60$--$100$ & $0.429$ & $5.961$ & $0.470$ &  &  &  & $0.233$ & $6.001$ & $0.279$ &  &  &  & $0.312$ & $5.862$ & $0.354$ &  &  &  \\
\cmidrule(lr){1-3}\cmidrule(lr){4-9}\cmidrule(lr){10-15}\cmidrule(lr){16-21}
\multirow[c]{9}{*}{SWaT} & \multirow[c]{3}{*}{front} & $10$--$15$ & $0.219$ & $5.848$ & $0.329$ & \multirow[c]{3}{*}{$0.495$} & \multirow[c]{3}{*}{$0.499$} & \multirow[c]{3}{*}{$0.503$} & $0.060$ & $5.832$ & $0.060$ & \multirow[c]{3}{*}{$0.501$} & \multirow[c]{3}{*}{$0.501$} & \multirow[c]{3}{*}{$0.516$} & $0.127$ & $5.817$ & $0.212$ & \multirow[c]{3}{*}{$0.503$} & \multirow[c]{3}{*}{$0.503$} & \multirow[c]{3}{*}{$0.509$} \\
 & & $10$--$30$ & $0.217$ & $5.846$ & $0.329$ &  &  &  & $0.042$ & $5.838$ & $0.042$ &  &  &  & $0.123$ & $5.816$ & $0.201$ &  &  &  \\
 & & $10$--$50$ & $0.214$ & $5.845$ & $0.323$ &  &  &  & $0.031$ & $5.840$ & $0.031$ &  &  &  & $0.118$ & $5.813$ & $0.199$ &  &  &  \\
\cmidrule(lr){2-21}
 & \multirow[c]{3}{*}{mid} & $45$--$50$ & $0.215$ & $5.846$ & $0.333$ & \multirow[c]{3}{*}{$0.532$} & \multirow[c]{3}{*}{$0.532$} & \multirow[c]{3}{*}{$0.525$} & $0.066$ & $5.834$ & $0.066$ & \multirow[c]{3}{*}{$0.518$} & \multirow[c]{3}{*}{$0.518$} & \multirow[c]{3}{*}{$0.520$} & $0.126$ & $5.821$ & $0.209$ & \multirow[c]{3}{*}{$0.520$} & \multirow[c]{3}{*}{$0.518$} & \multirow[c]{3}{*}{$0.507$} \\
 & & $45$--$65$ & $0.232$ & $5.847$ & $0.333$ &  &  &  & $0.048$ & $5.842$ & $0.048$ &  &  &  & $0.128$ & $5.821$ & $0.210$ &  &  &  \\
 & & $45$--$85$ & $0.214$ & $5.848$ & $0.336$ &  &  &  & $0.042$ & $5.841$ & $0.042$ &  &  &  & $0.123$ & $5.817$ & $0.204$ &  &  &  \\
\cmidrule(lr){2-21}
 & \multirow[c]{3}{*}{back} & $72$--$77$ & $0.215$ & $5.852$ & $0.329$ & \multirow[c]{3}{*}{$0.496$} & \multirow[c]{3}{*}{$0.497$} & \multirow[c]{3}{*}{$0.498$} & $0.066$ & $5.832$ & $0.066$ & \multirow[c]{3}{*}{$0.499$} & \multirow[c]{3}{*}{$0.499$} & \multirow[c]{3}{*}{$0.503$} & $0.127$ & $5.816$ & $0.203$ & \multirow[c]{3}{*}{$0.499$} & \multirow[c]{3}{*}{$0.500$} & \multirow[c]{3}{*}{$0.499$} \\
 & & $72$--$92$ & $0.224$ & $5.846$ & $0.340$ &  &  &  & $0.052$ & $5.830$ & $0.052$ &  &  &  & $0.126$ & $5.809$ & $0.209$ &  &  &  \\
 & & $60$--$100$ & $0.216$ & $5.848$ & $0.334$ &  &  &  & $0.041$ & $5.840$ & $0.041$ &  &  &  & $0.124$ & $5.814$ & $0.197$ &  &  &  \\
\cmidrule(lr){1-3}\cmidrule(lr){4-9}\cmidrule(lr){10-15}\cmidrule(lr){16-21}
\multirow[c]{9}{*}{Lorenz} & \multirow[c]{3}{*}{front} & $10$--$15$ & $0.235$ & $5.758$ & $0.234$ & \multirow[c]{3}{*}{$0.486$} & \multirow[c]{3}{*}{$0.486$} & \multirow[c]{3}{*}{$0.492$} & $0.275$ & $5.801$ & $0.278$ & \multirow[c]{3}{*}{$0.491$} & \multirow[c]{3}{*}{$0.490$} & \multirow[c]{3}{*}{$0.495$} & $0.249$ & $5.855$ & $0.251$ & \multirow[c]{3}{*}{$0.497$} & \multirow[c]{3}{*}{$0.497$} & \multirow[c]{3}{*}{$0.498$} \\
 & & $10$--$30$ & $0.239$ & $5.699$ & $0.235$ &  &  &  & $0.189$ & $5.872$ & $0.203$ &  &  &  & $0.223$ & $6.175$ & $0.213$ &  &  &  \\
 & & $10$--$50$ & $0.284$ & $5.663$ & $0.267$ &  &  &  & $0.178$ & $5.902$ & $0.179$ &  &  &  & $0.198$ & $6.214$ & $0.187$ &  &  &  \\
\cmidrule(lr){2-21}
 & \multirow[c]{3}{*}{mid} & $45$--$50$ & $0.267$ & $5.671$ & $0.254$ & \multirow[c]{3}{*}{$0.512$} & \multirow[c]{3}{*}{$0.512$} & \multirow[c]{3}{*}{$0.512$} & $0.258$ & $5.852$ & $0.277$ & \multirow[c]{3}{*}{$0.510$} & \multirow[c]{3}{*}{$0.511$} & \multirow[c]{3}{*}{$0.497$} & $0.280$ & $5.753$ & $0.294$ & \multirow[c]{3}{*}{$0.506$} & \multirow[c]{3}{*}{$0.506$} & \multirow[c]{3}{*}{$0.500$} \\
 & & $45$--$65$ & $0.253$ & $5.702$ & $0.249$ &  &  &  & $0.181$ & $5.898$ & $0.194$ &  &  &  & $0.272$ & $6.147$ & $0.270$ &  &  &  \\
 & & $45$--$85$ & $0.267$ & $5.676$ & $0.283$ &  &  &  & $0.207$ & $5.926$ & $0.200$ &  &  &  & $0.219$ & $6.218$ & $0.221$ &  &  &  \\
\cmidrule(lr){2-21}
 & \multirow[c]{3}{*}{back} & $72$--$77$ & $0.209$ & $5.603$ & $0.208$ & \multirow[c]{3}{*}{$0.507$} & \multirow[c]{3}{*}{$0.506$} & \multirow[c]{3}{*}{$0.509$} & $0.238$ & $5.798$ & $0.251$ & \multirow[c]{3}{*}{$0.499$} & \multirow[c]{3}{*}{$0.498$} & \multirow[c]{3}{*}{$0.496$} & $0.261$ & $5.719$ & $0.266$ & \multirow[c]{3}{*}{$0.510$} & \multirow[c]{3}{*}{$0.511$} & \multirow[c]{3}{*}{$0.500$} \\
 & & $72$--$92$ & $0.248$ & $5.608$ & $0.254$ &  &  &  & $0.173$ & $5.962$ & $0.196$ &  &  &  & $0.258$ & $6.113$ & $0.256$ &  &  &  \\
 & & $60$--$100$ & $0.266$ & $5.658$ & $0.250$ &  &  &  & $0.178$ & $5.958$ & $0.180$ &  &  &  & $0.229$ & $6.219$ & $0.220$ &  &  &  \\
\cmidrule(lr){1-3}\cmidrule(lr){4-9}\cmidrule(lr){10-15}\cmidrule(lr){16-21}
\multirow[c]{9}{*}{Jena Climate} & \multirow[c]{3}{*}{front} & $10$--$15$ & $0.169$ & $5.405$ & $0.274$ & \multirow[c]{3}{*}{$0.514$} & \multirow[c]{3}{*}{$0.515$} & \multirow[c]{3}{*}{$0.511$} & $0.164$ & $5.435$ & $0.164$ & \multirow[c]{3}{*}{$0.519$} & \multirow[c]{3}{*}{$0.519$} & \multirow[c]{3}{*}{$0.515$} & $0.170$ & $5.441$ & $0.262$ & \multirow[c]{3}{*}{$0.521$} & \multirow[c]{3}{*}{$0.522$} & \multirow[c]{3}{*}{$0.519$} \\
 & & $10$--$30$ & $0.229$ & $5.356$ & $0.330$ &  &  &  & $0.252$ & $5.376$ & $0.253$ &  &  &  & $0.251$ & $5.383$ & $0.331$ &  &  &  \\
 & & $10$--$50$ & $0.256$ & $5.344$ & $0.338$ &  &  &  & $0.243$ & $5.352$ & $0.248$ &  &  &  & $0.262$ & $5.368$ & $0.348$ &  &  &  \\
\cmidrule(lr){2-21}
 & \multirow[c]{3}{*}{mid} & $45$--$50$ & $0.201$ & $5.348$ & $0.324$ & \multirow[c]{3}{*}{$0.501$} & \multirow[c]{3}{*}{$0.504$} & \multirow[c]{3}{*}{$0.513$} & $0.175$ & $5.411$ & $0.175$ & \multirow[c]{3}{*}{$0.507$} & \multirow[c]{3}{*}{$0.507$} & \multirow[c]{3}{*}{$0.510$} & $0.157$ & $5.428$ & $0.233$ & \multirow[c]{3}{*}{$0.498$} & \multirow[c]{3}{*}{$0.502$} & \multirow[c]{3}{*}{$0.502$} \\
 & & $45$--$65$ & $0.211$ & $5.381$ & $0.304$ &  &  &  & $0.185$ & $5.398$ & $0.185$ &  &  &  & $0.231$ & $5.405$ & $0.313$ &  &  &  \\
 & & $45$--$85$ & $0.224$ & $5.405$ & $0.325$ &  &  &  & $0.200$ & $5.420$ & $0.200$ &  &  &  & $0.219$ & $5.433$ & $0.295$ &  &  &  \\
\cmidrule(lr){2-21}
 & \multirow[c]{3}{*}{back} & $72$--$77$ & $0.175$ & $5.443$ & $0.282$ & \multirow[c]{3}{*}{$0.528$} & \multirow[c]{3}{*}{$0.529$} & \multirow[c]{3}{*}{$0.514$} & $0.149$ & $5.513$ & $0.149$ & \multirow[c]{3}{*}{$0.517$} & \multirow[c]{3}{*}{$0.517$} & \multirow[c]{3}{*}{$0.507$} & $0.173$ & $5.527$ & $0.263$ & \multirow[c]{3}{*}{$0.518$} & \multirow[c]{3}{*}{$0.519$} & \multirow[c]{3}{*}{$0.504$} \\
 & & $72$--$92$ & $0.220$ & $5.454$ & $0.296$ &  &  &  & $0.190$ & $5.477$ & $0.190$ &  &  &  & $0.231$ & $5.487$ & $0.321$ &  &  &  \\
 & & $60$--$100$ & $0.223$ & $5.442$ & $0.317$ &  &  &  & $0.225$ & $5.463$ & $0.225$ &  &  &  & $0.237$ & $5.472$ & $0.313$ &  &  &  \\
\cmidrule(lr){1-3}\cmidrule(lr){4-9}\cmidrule(lr){10-15}\cmidrule(lr){16-21}
\multirow[c]{9}{*}{\makecell{S\&P 500\\Sectors}} & \multirow[c]{3}{*}{front} & $10$--$15$ & $0.104$ & $5.086$ & $0.191$ & \multirow[c]{3}{*}{$0.507$} & \multirow[c]{3}{*}{$0.507$} & \multirow[c]{3}{*}{$0.511$} & $0.112$ & $5.395$ & $0.106$ & \multirow[c]{3}{*}{$0.514$} & \multirow[c]{3}{*}{$0.514$} & \multirow[c]{3}{*}{$0.506$} & $0.150$ & $5.433$ & $0.172$ & \multirow[c]{3}{*}{$0.519$} & \multirow[c]{3}{*}{$0.519$} & \multirow[c]{3}{*}{$0.514$} \\
 & & $10$--$30$ & $0.158$ & $5.123$ & $0.235$ &  &  &  & $0.163$ & $5.443$ & $0.168$ &  &  &  & $0.264$ & $5.567$ & $0.272$ &  &  &  \\
 & & $10$--$50$ & $0.179$ & $5.142$ & $0.253$ &  &  &  & $0.187$ & $5.449$ & $0.179$ &  &  &  & $0.243$ & $5.648$ & $0.270$ &  &  &  \\
\cmidrule(lr){2-21}
 & \multirow[c]{3}{*}{mid} & $45$--$50$ & $0.136$ & $5.260$ & $0.186$ & \multirow[c]{3}{*}{$0.499$} & \multirow[c]{3}{*}{$0.499$} & \multirow[c]{3}{*}{$0.507$} & $0.169$ & $5.706$ & $0.172$ & \multirow[c]{3}{*}{$0.502$} & \multirow[c]{3}{*}{$0.502$} & \multirow[c]{3}{*}{$0.501$} & $0.188$ & $5.607$ & $0.214$ & \multirow[c]{3}{*}{$0.505$} & \multirow[c]{3}{*}{$0.505$} & \multirow[c]{3}{*}{$0.508$} \\
 & & $45$--$65$ & $0.164$ & $5.196$ & $0.210$ &  &  &  & $0.177$ & $5.636$ & $0.172$ &  &  &  & $0.261$ & $5.653$ & $0.270$ &  &  &  \\
 & & $45$--$85$ & $0.177$ & $5.226$ & $0.240$ &  &  &  & $0.171$ & $5.670$ & $0.157$ &  &  &  & $0.225$ & $5.692$ & $0.244$ &  &  &  \\
\cmidrule(lr){2-21}
 & \multirow[c]{3}{*}{back} & $72$--$77$ & $0.092$ & $5.315$ & $0.162$ & \multirow[c]{3}{*}{$0.480$} & \multirow[c]{3}{*}{$0.480$} & \multirow[c]{3}{*}{$0.481$} & $0.126$ & $5.738$ & $0.100$ & \multirow[c]{3}{*}{$0.479$} & \multirow[c]{3}{*}{$0.479$} & \multirow[c]{3}{*}{$0.484$} & $0.174$ & $5.784$ & $0.178$ & \multirow[c]{3}{*}{$0.489$} & \multirow[c]{3}{*}{$0.488$} & \multirow[c]{3}{*}{$0.488$} \\
 & & $72$--$92$ & $0.143$ & $5.350$ & $0.207$ &  &  &  & $0.145$ & $5.767$ & $0.139$ &  &  &  & $0.279$ & $5.783$ & $0.293$ &  &  &  \\
 & & $60$--$100$ & $0.187$ & $5.298$ & $0.232$ &  &  &  & $0.153$ & $5.720$ & $0.162$ &  &  &  & $0.258$ & $5.710$ & $0.278$ &  &  &  \\
\bottomrule
\end{tabular}}
\tpnw{\textwidth}
\begin{tablenotes}[flushleft]
\scriptsize

\item[] Results cover three continuous-time backbones, six datasets, and nine position--size configurations. Str., Del., and Upd. are stored, deleted, and updated reproduction errors. Attack AUCs are post-deletion means over $32$ marker-matched games per window, aggregated across three sizes ($96$ games) and reported to three decimals. Chance level is $0.5$.
\end{tablenotes}
\end{threeparttable}
\end{table*}

\subsection{Architecture-Aware Membership Inference}
\label{sec:eval-adaptive}
We give an adversary that knows the \sys\ design direct access to checkpoint
residue and to the internal slow state, and test the two channels a knowledgeable
attacker exploits. These diagnostics extend beyond the inference-only adversary
and output-query guarantee of \S\ref{sec:problem}.

\begin{figure}[t]
\centering
\subfloat[Recovery by sensor-fault type.\label{fig:recovery-breadth}]{\includegraphics[width=0.5\columnwidth]{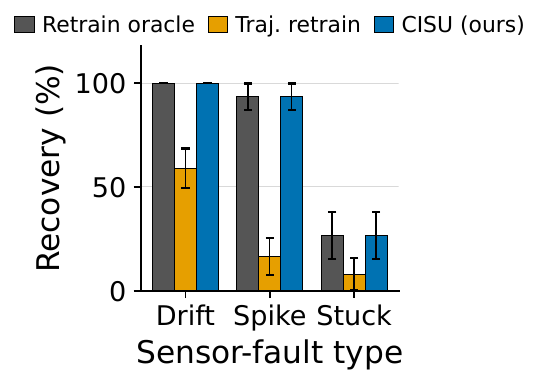}}\hfil
\subfloat[Recovery against collateral (log).\label{fig:recovery-tradeoff}]{\includegraphics[width=0.5\columnwidth]{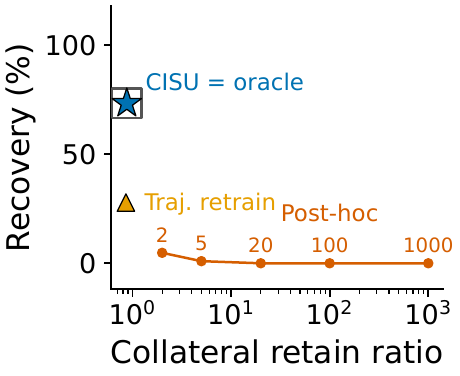}}
\caption{\rev{Utility recovery after removing a corrupted segment, over five forecasting
domains on the \textsc{Ltc} backbone (error bars are the standard error).}}
\label{fig:recovery}
\end{figure}

\smallskip\noindent\textbf{Released-artifact residue.} The released model is
inference-only with the deleted unit's slot purged. A naive checkpoint that instead
retains the deleted unit's fast-block slot leaks membership from slot existence
alone (AUC $1.000$). Canonical release purges the block, gate, slot identifier,
metadata, and all training state, which eliminates this residue channel.

\smallskip\noindent\textbf{Within-trajectory boundary leakage.} 
A natural continuous-time probe is whether the shared slow backbone carries the deleted segment across its boundary into retained context. We give a white-box adversary the slow state and output at $t_a{-}1$ and \rev{$t_b\,..\,t_b{+}7$}, the cells adjacent to and downstream of the window. \rev{A cross-fitted logistic attack on these features scores $32$ member and non-member pairs matched for nuisance factors, over three seeds. On the pre-deletion window the same attack separates members at AUC $0.99$--$1.00$. After deletion the attacked features are bit-identical to those of the deletion oracle (Definition~\ref{def:oracle}), and the boundary AUC therefore equals the oracle's AUC in all eighteen architecture and domain cells (range $0.417$--$0.667$, Appendix~\ref{app:adaptive}, Table~\ref{tab:adaptive}).}

\subsection{Utility Recovery after Data Corruption}
\label{sec:eval-utility}
The second deletion motivation is data quality, where a corrupted training
segment degrades the model and the operator removes it to recover clean
behavior. We inject a subsequence sensor
fault~\cite{lai2021revisiting,sharma2010sensor,windmann2026sensorfault} into a window of twelve
trajectories, on the five forecasting domains with the \textsc{Ltc} backbone,
one of a calibration drift, a stuck-at reading, or a transient spike, and measure how
much of the clean-retrain utility each method restores on those trajectories, against
the degradation it causes on the others (Fig.~\ref{fig:recovery}).

\rev{Since the fault lies in the targets, the retain-only backbone of \sys\ is the model retrained
without the corrupted windows, and \sys\ is plotted at this oracle's value for every fault and
domain} (Fig.~\ref{fig:recovery-breadth}). \rev{Deleting the window reverts to it} at constant $\bigoh(1)$ cost. The amount
recovered follows the fault, full for a drift, near-full for a spike, and present only where a
stuck-at reading degraded the model. \rev{Retraining without the affected trajectories recovers on average $59\%$ of the drift loss
and $16\%$ and $8\%$ of the spike and stuck-at losses}, and retrofit editing (the gradient unlearning of
\S\ref{sec:eval-exact}) \rev{recovers at most $4.8\%$ on average at any budget}, inflating the collateral error by up to
three orders of magnitude (Fig.~\ref{fig:recovery-tradeoff}).

\smallskip\noindent\textbf{Real attack-poisoned segments.} We delete a real corruption. On the
Secure Water Treatment testbed~\cite{goh2016swat}, segments recorded under live cyber-attacks are
poisoned training data. \rev{When they make up a fraction $\phi$ of the training set, the clean-test error rises by
$35\%$ ($\phi{=}0.2$) to $50\%$ ($\phi{=}0.4$). Deleting the attack windows recovers
up to $64\%$ of that loss} at $\bigoh(1)$.

\subsection{Backbone Utility and the Cost of Isolation}
\label{sec:eval-tax}
The continuous-time backbone is itself competitive, and the isolation tax of
staged training stays within noise at the operating point (Appendix~\ref{app:baselines}). Table~\ref{tab:baselines} compares all three CT
cells against three discrete-time families trained under the same task protocol, a causal
Transformer~\cite{vaswani2017attention}, an LSTM~\cite{hochreiter1997lstm}, and a temporal
convolutional network~\cite{bai2018tcn}. These comparators are trained without any deletion
constraint. The CT backbones lie in the same narrow band on Human
Activity, Hopper and Lorenz, remain close to the much larger discrete families on the Jena
Climate forecast, and reach this utility at \rev{three to $17\times$} fewer parameters, while adding
the exact $\bigoh(1)$ deletion that the discrete baselines do not provide.

\smallskip\noindent\textbf{The isolation tax stays within noise to $\phi\approx0.4$.} The tax is the
accuracy or error gap between the \sys\ model and an unconstrained model of the same backbone
width. Table~\ref{tab:segtax} sweeps the editable fraction $\phi$ from $0.05$ to the
everything-editable limit $\phi{=}0.8$. At the operating point of a single medium segment
($\phi{=}0.2$), and through $\phi\approx0.4$, the tax stays within noise on Human Activity and the five forecasting domains
alike, and it grows only toward the everything-editable corner, where the shared backbone is
starved of data, the degenerate regime we flag in \S\ref{sec:discussion}. The structure imposes
no measurable tax at a modest fraction because the retained behavior runs on the slow backbone alone, the same
object as the baseline trained and then frozen. Naive joint training with a global gradient clip
instead produces a spurious tax of $+0.196$, an optimization artifact the staged schedule
removes. Varying the backbone width $d_s\in\{32,64,96,128\}$ (Appendix~\ref{app:baselines}) leaves the
tax within noise at every width and architecture, with retain preservation structural throughout
($\norm{\Delta\hs}=0$).

\smallskip\noindent\textbf{Matched constraints separate quarantine from keyed capacity.}
Tables~\ref{tab:meth-all} and~\ref{tab:cov-all} report overall method
performance and coverage. Table~\ref{tab:matched-constraint} then isolates the
role of quarantine while holding the relevant budgets fixed.
\begin{table}[!t]
\centering
\caption{Matched-constraint \textsc{Ltc} audit.}
\label{tab:matched-constraint}
\begin{threeparttable}
\scriptsize
\setlength{\tabcolsep}{1.25pt}
\renewcommand{\arraystretch}{0.95}
\begin{tabular*}{\columnwidth}{@{\extracolsep{\fill}}c|ccccccc}
\toprule
\multicolumn{1}{c}{\textbf{Arm}} & \makecell{\textbf{HA}\\\textbf{acc.$\uparrow$}}
& \makecell{\textbf{Lor.}\\\textbf{MSE$\downarrow$}}
& \makecell{\textbf{SWaT}\\\textbf{MSE$\downarrow$}}
& \makecell{\textbf{$|\Delta P|$}\\\textbf{$(\%)\downarrow$}}
& \makecell{\textbf{retain}\\\textbf{$\Delta_{\max}\downarrow$}}
& \makecell{\textbf{delete}\\\textbf{time$\downarrow$}}
& \makecell{\textbf{delete}\\\textbf{work$\downarrow$}}\\
\midrule
Unconstr. \textsc{Ltc} & $0.816$ & $0.196$ & $0.0393$ & $\leq0.53$ & --- & --- & ---\\
\rowcolor{takeawayblue!40}\sys & $0.803$ & $0.186$ & $0.0390$ & $0$ & $0$ & $0.046$ ms & $\bigoh(1)$\\
keyed-nq & $0.798$ & $0.201$ & $0.0408$ & $0$ & $0$ & $0.035$ ms & $\bigoh(1)$\\
Retrain & $0.826$ & $0.185$ & $0.0382$ & $\leq0.53$ & $4.844$ & $89.77$ s & $\bigoh(N)$\\
SISA-CT & $0.653$ & $0.587$ & $0.0442$ & $\leq1.76$ & $1.879$ & $23.37$ s & $\bigoh(N/S)$\\
\bottomrule
\end{tabular*}
\tpnw{\columnwidth}
\begin{tablenotes}[flushleft]
\scriptsize
\item[] Results cover $27$ configurations. Utility is the within-domain mean. $\Delta_{\max}$ and $|\Delta P|$ are maxima, and time is mean single-member deletion. Unconstr.\ \textsc{Ltc} and SISA-CT match \sys\ within $0.53\%$ and $1.76\%$ of parameters. Keyed-nq is the keyed non-quarantined control.
\end{tablenotes}
\end{threeparttable}
\end{table}

We compare five \textsc{Ltc} arms over Human Activity, Lorenz, and SWaT, three values of
$\phi$, and three seeds, matched on data, training budget, and total parameter
count. In addition to \sys, \emph{keyed-nq}, and \emph{SISA-CT}, the table includes
an unconstrained plain-\textsc{Ltc} utility reference and a retrain oracle.
Their nearest integer width is within $0.53\%$ of \sys's parameter count.
\sys\ masks the editable segment, whereas \emph{keyed-nq} uses the same keyed
blocks and $\bigoh(1)$ deletion but lets the backbone absorb that segment.
\emph{SISA-CT} uses four parameter-matched trajectory shards and retrains the affected shard.
Removing quarantine provides no systematic utility improvement. Mean retained
utility for \sys\ versus keyed-nq is $0.803$ versus $0.798$ accuracy on Human
Activity, $0.186$ versus $0.201$ MSE on Lorenz, and $0.0390$ versus $0.0408$ MSE
on SWaT. Yet keyed-nq retains membership signal after block removal, with LiRA AUC
$0.893$ and all $27/27$ configurations above $0.5$. The retrain oracle reaches comparable
utility but moves retained outputs by as much as $4.844$ and takes $89.77$
seconds per deletion. SISA-CT reaches $1.879$ and $23.37$ seconds, versus
$0.046$ ms and $\Delta=0$ for \sys. Thus the decisive distinction is quarantine,
not the mere presence of keyed capacity.

\smallskip\noindent\textbf{Editable-region granularity and fragmentation.} Table~\ref{tab:segtax} ablates the region structure at the construction's actual
unit, a within-trajectory segment, against the whole-sequence quarantine of the
sweep above (\textsc{Ltc}, three seeds). \rev{Up to $\phi{=}0.4$, a within-trajectory segment and a whole sequence cost
the same on \textsc{Ltc}. The segment costs more for \textsc{CfC} on S\&P\,500
(at $\phi{=}0.2$, $+0.009$ for a whole sequence against $+0.029$ for a
segment)}, since removing a segment from inside a trajectory breaks a continuity that removing a whole
sequence does not. Fixing the editable budget and splitting it into $k$ pieces leaves the tax flat
or mildly growing, while the construction cost grows linearly in $k$, one fast block per piece
\rev{($5$, $9$, $19$, $36$\,s for $k=1,2,4,8$)}. Deleting one of the $k$ blocks, or a same-sample subset
at once, leaves every retained output unchanged ($\Delta=0$ at every $k$, all \rev{$84$} cells).

\smallskip\noindent\textbf{Granular subset deletion.} \sys\ deletes a subset and keeps the remaining units.
On Human Activity with eight members, deleting $\{0,1,2,3\}$ removes exactly
their four keyed contributions while the kept $\{4,5,6,7\}$ retain canary recall
$1.000$ and validation accuracy is unchanged. The same holds in a $24$-unit
stress test. Every deleted unit loses its keyed contribution while every surviving unit
and retained output changes by exactly zero. Within one sequence, deleting any subset of co-located segments
reverts those segments and leaves the kept segments and retained outputs untouched ($\Delta=0$ on
every dataset, architecture and seed), so granular deletion is exact across samples and inside
one sample.
An ablation on the \textsc{Ltc} backbone shows that all four mechanisms, the
block-triangular split, the gradient isolation, the output-keying, and the staged
schedule, are load-bearing for the exactness guarantee (Appendix~\ref{app:ablation}).

\section{Discussion}
\label{sec:discussion}

\subsection{Scope of the Contribution}
\sys\ instantiates prospective isolation at continuous-time segment granularity,
where a deletable unit lies inside a shared, stateful trajectory rather than
forming a discrete sample or shard. Its block-triangular split, gradient
isolation, and output-keying together yield exact, grid-invariant deletion of a
continuous segment. The retrospective analysis in
\S\ref{sec:obstruction} complements this construction by showing why local
editing is ineffective after a segment enters shared dynamics in our measured
regimes. Output-keying makes deletion exact, and the slow/fast time-constant gap
plays a secondary, approximate role. Where a deletable region carries no output
gate, a fast block with time constant $\tau$ confines a deletion's forward
footprint to roughly $\tau$ around the segment, which instantiates the escapable
corner of \S\ref{sec:obstruction} (Appendix~\ref{app:timeconst}).

\subsection{Complexity}
\label{sec:complexity}
\rev{We analyze training and deletion costs here, and Appendix~\ref{app:complexity} gives the remaining cost details.} We write $N$ for the number of training
timesteps, $d_s$ and $d_f$ for the slow and fast state widths, $p_s$ and $p_f$ for
their parameter counts, $K$ for the number of deletable units, $N_E=\sum_k|u_k|$ for the
total editable length, and $\phi=N_E/N$ for the editable fraction. \emph{Training} is
staged. The backbone trains on the $(1-\phi)N$ retain timesteps at a per-step cost
$\bigoh(d_s^2)$, and each fast block trains on its own segment at $\bigoh(d_f^2)$ per
step, so with stage budgets $E_1$ and $E_2$ the total is
\begin{equation}
\label{eq:traincost}
T_{\text{train}}=\bigoh\big(E_1\,(1-\phi)N\,d_s^2 + E_2\,d_f^2\,N_E\big).
\end{equation}

\emph{Deletion} removes one fast block by zeroing $\thf^{(k)}$. It touches no data and
runs no optimization. For $P_f$ stored fast-block parameters,
$T_{\text{del}}=\bigoh(P_f)$ and is therefore $\bigoh(1)$ with respect to $N$, $K$,
and $d_s$ when the block shape is fixed (Corollary~\ref{cor:cost}). Because
segment-to-slot binding precedes deletion, the operation consists of keyed lookup
and $P_f$ parameter writes, and provisioning and fitting are accounted for in
$T_{\text{train}}$. A full retrain costs
$\bigoh(E_1 N d_s^2)$ and a SISA shard retrain $\bigoh(E_1 (N/S) d_s^2)$ for $S$
shards, both growing with the data. In the matched eight-unit deletion of Table~\ref{tab:meth-all}, direct lookup, traversal, and zeroing take \rev{$29.3$--$93.9\,\mu$s} against \rev{$53.32$--$999.53$} seconds for retraining, a gap that
widens with $N$.

\subsection{Deployment and Limitations}
The evaluated domains instantiate provisioned deletion for consent withdrawal,
sensor corruption, mislabeled maneuvers, and poisoned industrial-control
windows. The exact guarantee applies to units routed through the editable
interface before their content reaches the backbone. Data outside that interface
remains in the retrospective regime described in \S\ref{sec:obstruction}.
Online designation (\S\ref{sec:online}) operates within a pool of $K$ active
slots. Deletion recycles a slot, while committing its content through rebaseline
ends that segment's constant-time deletability. \rev{Co-located units are each deleted
without refitting (Remark~\ref{rem:delscope}).}

\section{Conclusion}
\label{sec:conclusion}

We study the exact unlearning of temporal segments in \textit{continuous-time} models. We propose \sys, which isolates deletable segments from the shared backbone and enables granular and constant-time deletion. \sys\ preserves retained utility, returns membership-inference signals to chance, and deletes over $10^5\times$ faster than sharded retraining.

\section*{Ethics Considerations}
This work recruited no participants and collected no new personal data. The
experiments use public, licensed, or synthetic datasets, and all poisoning
experiments run offline on stored traces rather than operational systems. Raw
SWaT traces are not redistributed because their use is governed by the data
provider's terms. The principal risk is applying an exact-deletion claim beyond
its stated scope. We therefore state the prospective provisioning and
released-artifact assumptions explicitly and distinguish the proved deletion guarantee
from empirical membership-inference evidence.

\section*{Open Science}
An anonymized artifact accompanies this submission at \textcolor{teal}{\url{https://anonymous.4open.science/r/CT_Unlearning-EDD5}}.

It includes the CISU
implementation, pinned dependencies, tests, experiment drivers, reproduction
commands, redistributable data caches, and raw per-seed records for the timing
and matched-constraint studies. The remaining reported results can be
regenerated from the documented CPU workflows. For SWaT, the artifact provides
the preprocessing script and placement instructions but omits the
license-restricted raw traces. Upon acceptance, we will archive the artifact at
a stable public repository and submit it for artifact evaluation.

\section*{Acknowledgement (Generative AI Usage)}
During manuscript preparation, the authors made limited use of LLMs (GPT-5.6 and Claude Opus 5) only for language editing, including grammar refinement and typo correction. All conceptual content, technical descriptions, data analysis, and reported results were developed entirely by the authors. No section of the manuscript was generated by generative AI or directly reproduced from LLM outputs. The authors remain fully responsible for the paper and artifact.

\bibliographystyle{IEEEtran}
\bibliography{refs}

\appendix
\appendices
\section{Notation}
Table~\ref{tab:notation} summarizes the main notation.

\label{app:notation}

\begin{table}[h]
\caption{Notation.}
\label{tab:notation}
\centering
\begin{threeparttable}
\resizebox{\columnwidth}{!}{%
\begin{tabular}{c|l}
\toprule
\textbf{Symbol} & \multicolumn{1}{c}{\textbf{Meaning}} \\
\midrule
$x_i(\cdot)$ & Input trajectory $i$. \\
$h(t)$ & Hidden state at time $t$. \\
$\theta$ & Model parameters. \\
$r_\theta$ & Readout, $\hat{y}(t)=r_\theta(h(t))$. \\
$u=(i,[t_a,t_b])$ & Deletable unit, segment $[t_a,t_b]$ of trajectory $i$. \\
$\retain$ & Retain set (all outputs but $u$). \\
$\Delta$ & Retain-output change under deletion ($0$ if exact). \\
$\gu$ & Forget direction $\partial \segloss/\partial\theta$. \\
$J_\retain,\,P_\retain$ & Retain Jacobian and row-space projector. \\
$\rho_\perp(\gu)$ & Retain-orthogonal fraction of $\gu$ (slack). \\
$\sigma_{+}$ & Smallest nonzero singular value of $J_\retain$. \\
\midrule
$\hs,\hf$ & Slow (retain) and fast (deletable) states. \\
$\ths,\thf$ & Slow and fast parameters. \\
$\fs,\ff$ & Slow and fast vector fields. \\
$\rs,\rf$ & Slow and fast readouts. \\
\delmask & Gate selecting deletable cells. \\
$\tau$ & Fast-block time constant. \\
\bottomrule
\end{tabular}%
}
\end{threeparttable}
\end{table}

\section{Metric-Invariance of the Obstruction}
\label{app:metric}
This proves the metric-invariance of the first-order obstruction claimed in
\S\ref{sec:obstruction}.
\begin{proposition}[Metric-invariance of the obstruction]
\label{prop:metric}
The first-order condition of Proposition~\ref{prop:equiv} is metric-invariant. For
any positive-definite preconditioner $M$ (a Riemannian or natural-gradient metric),
the retain-safe directions remain $\ker J_\retain$ and a retain-safe forget edit
exists if and only if $\gu\notin\Rspan$, independently of $M$.
\end{proposition}

The invariance concerns the existence condition. The quantities $\rho_\perp$,
$\sigma_{+}$, the budget $B$, and the floor in~\eqref{eq:floor} depend on the
chosen parameterization and rescale under preconditioning.

\section{Continuity Bound and Continuous-Time Floor}
\label{app:ctfloor}
This refines the first-order floor of Lemma~\ref{lem:floor} into the continuous-time
form discussed in \S\ref{sec:obstruction}.
\begin{proposition}[Continuity bound on the residual]
\label{prop:modulus}
Write $\gamma(t)=D_\theta \hat{y}_i(t)\in\mathbb{R}^{m\times p}$, let $P_\retain$
project onto the retain span, and assume $\gu\neq 0$. Suppose the retain Jacobian
contains every coordinate row of each $\gamma(s_j)$, so
$(I-P_\retain)\gamma(s_j)^{\top}=0$, that every $t\in[t_a,t_b]$ lies
within $\delta$ of some $s_j$, and that $\gamma$ is $L$-Lipschitz in operator norm
on an interval containing $[t_a,t_b]$ and all $s_j$, with
$\norm{\gamma(t)-\gamma(s)}_{\mathrm{op}}\le L|t-s|$. Then
\begin{equation}
\label{eq:modulus}
\rho_\perp(\gu) = \frac{\norm{(I-P_\retain)\,\gu}}{\norm{\gu}}
  \le \frac{L\,\delta\,\norm{\ell'}_{1}}{\norm{\gu}}.
\end{equation}
\end{proposition}

\begin{corollary}[Continuous-time disturbance floor]
\label{cor:ct-floor}
Under the assumptions of Proposition~\ref{prop:modulus}, write
$\bar\rho=L\delta\norm{\ell'}_{1}/\norm{\gu}$ and suppose $\bar\rho<1$. Then any edit
$\Delta\theta$ with $\norm{\Delta\theta}\le B$ and
$\langle\gu,\Delta\theta\rangle\ge\mu>0$ induces a retain disturbance
\begin{equation}
\label{eq:ct-floor}
\norm{J_\retain\,\Delta\theta}\ \ge\
\sigma_{+}\,\frac{\max\!\big(0,\ \mu-L\delta\norm{\ell'}_{1}B\big)}
{\sqrt{\norm{\gu}^{2}-(L\delta\norm{\ell'}_{1})^{2}}},
\end{equation}
with $\sigma_{+}$ the smallest nonzero singular value of $J_\retain$ as in
Lemma~\ref{lem:floor}.
\end{corollary}

\section{Time-Constant Confinement and the Escapable Corner}
\label{app:timeconst}
Output-keying confines a deletion exactly, and the time-constant gap between the
slow and fast blocks plays a secondary, approximate role. Where the deletable region
carries no output gate, so that a keyed interval cannot be declared, a fast block
with time constant $\tau$ confines a deletion's forward footprint to roughly
$\tau$ around the segment. This confinement is approximate rather than exact.

The regime instantiates the escapable corner of \S\ref{sec:obstruction}. A segment
that is fast relative to the protected dynamics leaves the retain span over a short
horizon and retains a usable retain-orthogonal residual, whereas a segment evolving
on the backbone's own timescale does not, which is the case we measure in
\S\ref{sec:obstruction}. The exact guarantee of Theorem~\ref{thm:exact} does not
rest on this gap. Its hypotheses constrain the state split, the gradient isolation,
the keying, and the per-block training, and none of them refers to $\tau$.

\section{Grid Invariance}
\label{app:grid}
We prove the construction's grid invariance from \S\ref{sec:construction}.
\begin{proposition}[Grid invariance]
\label{prop:grid}
The continuum statements of Lemmas~\ref{lem:state}--\ref{lem:confine} and
Theorem~\ref{thm:exact} hold exactly. They remain exact at any finite step for a
structure-preserving discretization of~\eqref{eq:blocktri}, one that inherits both
the slow/fast triangularity and the block-diagonal fast structure. Its slow
stages, step-size selection, acceptance decisions, dense output, solver stopping,
and any numerical normalization depend only on $(\hs,x_s,\ths,t)$ and a
deletion-independent time schedule, and each surviving block's discrete update and
solver controls depend only on $(\hs,\hf^{(j)},x,\ths,\thf^{(j)},t)$ and a
deletion-independent per-block schedule, reading no state or control information
from any other block. A fixed-step scheme qualifies when its discrete updates
preserve both structures, as the standard one-step schemes we use do.
For a convergent integrator, consistent and stable, whose step control reads
the joint state, the deletion discrepancy instead converges to zero as steps
and tolerances tighten. The
cells affected by deleting a unit are the discretization of the same continuous gate
on $[t_a,t_b]$.
\end{proposition}

The equalities above are exact-arithmetic statements. Bitwise equality also
requires identical slow-path arithmetic, verified in \S\ref{sec:eval-grid}.

\section{Isolation-Module Flexibility}
\label{app:flex}
To test the module flexibility claimed in \S\ref{sec:eval-generality}, over one frozen,
segment-quarantined slow backbone we fit two keyed read-only modules, the
recurrent continuous-time fast block (the \sys\ default) and a static keyed adapter (a small
MLP read-off over $[\hs;x]$), on four canaries that stress different temporal structure, from
a constant secret to a path-dependent total-variation target. On Lorenz with \textsc{Ltc},
over three seeds, the recurrent and static modules obtain stored-fit errors of
$0.11$--$0.82$ and $0.08$--$0.78$, respectively. Both reach exact retain $\Delta=0$ after
deletion, with maximum drift at most $0.009$ across the tested explicit-Euler grids.

\section{Ablation: Each Mechanism Is Necessary}
\label{app:ablation}
Table~\ref{tab:ablation} removes one mechanism at a time on the \textsc{Ltc} backbone and
reports the resulting damage to the guarantee. Each of the three structural
mechanisms, and the staged schedule, is load-bearing.

\smallskip
\noindent\textbf{State coupling.} Letting the fast block feed the slow backbone moves the
slow state by $\norm{\Delta\hs}=6.7$ and shifts retained outputs by $+0.28$, against zero for the
block-triangular split. \textbf{Gradient isolation.} Detaching the slow readout while the slow state
still feeds the fast block leaves the deletable loss a gradient of norm $2.1$--$14.7$ into
$\ths$, against zero under full detachment. \textbf{Output confinement.} A usage penalty in place of
the \delmask\ gate moves retained cells by $1.7\times10^{-2}$, against zero with keying.
\textbf{Training schedule.} Naive joint training with a global clip reports a spurious tax of
$+0.196$, an artifact the staged schedule removes ($-0.003$).

\begin{table}[!htbp]
\centering
\caption{Ablation of \sys.}
\label{tab:ablation}
\begin{threeparttable}
\footnotesize\setlength{\tabcolsep}{4pt}
\resizebox{\columnwidth}{!}{%
\begin{tabular}{ll|cc}
\toprule
\textbf{Mechanism} & \multicolumn{1}{c}{\textbf{Variant}} & \textbf{Retain disturbance} & \textbf{Exact} \\
\midrule
 & non-triangular          & $\norm{\Delta\hs}=6.7$ & \xmark \\
\rowcolor{takeawayblue!40}\multirow[c]{-2}{*}{State split} & block-triangular (ours) & $\norm{\Delta\hs}=0$   & \cmark \\
\midrule
 & readout-detach only  & $\norm{\nabla_{\ths}\segloss}=2.1\text{--}14.7$ & \xmark \\
\rowcolor{takeawayblue!40}\multirow[c]{-2}{*}{Grad.\ isolation} & full detach (ours)   & $\norm{\nabla_{\ths}\segloss}=0$ & \cmark \\
\midrule
 & usage penalty & retain $\Delta=1.7\times10^{-2}$ & \xmark \\
\rowcolor{takeawayblue!40}\multirow[c]{-2}{*}{Confinement} & \delmask\ keying (ours) & retain $\Delta=0$                & \cmark \\
\midrule
 & joint $+$ global clip   & tax $=+0.196$ & \xmark \\
\rowcolor{takeawayblue!40}\multirow[c]{-2}{*}{Schedule} & staged (ours)           & tax $=-0.003$ & \cmark \\
\bottomrule
\end{tabular}%
}
\tpnw{\columnwidth}
\begin{tablenotes}[flushleft]
\scriptsize
\item[] 
Each pair compares one ablated mechanism with the corresponding \sys\ configuration. Tax is the utility \rev{loss} relative to the matched unconstrained backbone.
\end{tablenotes}
\end{threeparttable}
\end{table}

\section{Backbone Utility and Isolation-Tax Tables}
\label{app:baselines}
Table~\ref{tab:baselines} reports the backbone utility and the quarantine and
fragmentation tax analyzed in \S\ref{sec:eval-tax} and \S\ref{sec:discussion}.
\begin{table*}[t]\centering
\caption{Backbone utility and isolation tax.}
\label{tab:baselines}
\label{tab:segtax}
\begin{threeparttable}
\footnotesize\setlength{\tabcolsep}{6pt}
\resizebox{\textwidth}{!}{%
\begin{tabular}{l|cccccc|ccc}
\toprule
\multirow[c]{2}{*}{\text{Method / setting}} & \multicolumn{6}{c|}{\textbf{Domains}} & \multicolumn{3}{c}{\textbf{Cost}} \\
\cmidrule(lr){2-7}\cmidrule(lr){8-10}
 & HA (acc.\,$\uparrow$) & Hopper ($\downarrow$) & SWaT ($\downarrow$) & Lorenz ($\downarrow$) & Jena Climate ($\downarrow$) & S\&P\,500 ($\downarrow$) & Params & Train (s) & Delete (s)\,$\downarrow$ \\
\midrule
\multicolumn{10}{l}{\text{Backbone utility (absolute), standard time-series baselines with no built-in deletability}} \\
\midrule
Transformer & \rev{$0.824{\pm}0.022$} & $0.115{\pm}0.005$ & \rev{$0.038{\pm}0.005$} & \rev{$0.174{\pm}0.003$} & $0.205{\pm}0.003$ & \rev{$0.333{\pm}0.015$} & \rev{$85$K} & \rev{$39$} & N/A \\
LSTM & $0.837{\pm}0.025$ & $0.118{\pm}0.005$ & \rev{$0.040{\pm}0.004$} & $0.157{\pm}0.010$ & $0.168{\pm}0.006$ & $0.270{\pm}0.005$ & \rev{$117$K} & \rev{$64$} & N/A \\
TCN & $0.846{\pm}0.003$ & $0.115{\pm}0.007$ & \rev{$0.039{\pm}0.005$} & $0.161{\pm}0.005$ & $0.150{\pm}0.005$ & $0.263{\pm}0.013$ & \rev{$41$K} & \rev{$63$} & N/A \\
\midrule
\multicolumn{10}{l}{\text{Continuous-time backbones (ours, with exact $\bigoh(1)$ deletion)}} \\
\midrule
Neural-ODE & $0.830{\pm}0.021$ & $0.113{\pm}0.005$ & \rev{$0.038{\pm}0.004$} & $0.179{\pm}0.012$ & $0.165{\pm}0.006$ & $0.568{\pm}0.011$ & $12$K & \rev{$89$} & \rev{$\mathbf{6.38{\times}10^{-5}}$} \\
\textsc{CfC} & $0.827{\pm}0.023$ & $0.113{\pm}0.005$ & $0.037{\pm}0.003$ & $0.172{\pm}0.007$ & $0.156{\pm}0.006$ & $0.507{\pm}0.007$ & \rev{$12$K} & \rev{$23$} & \rev{$\mathbf{5.69{\times}10^{-5}}$} \\
\rowcolor{takeawayblue!40}\textsc{Ltc} & $0.763{\pm}0.023$ & $0.128{\pm}0.007$ & \rev{$0.038{\pm}0.004$} & $0.193{\pm}0.011$ & $0.287{\pm}0.011$ & $0.647{\pm}0.014$ & $7$K & \rev{$81$} & \rev{$\mathbf{7.90{\times}10^{-5}}$} \\
\midrule
\multicolumn{10}{l}{\text{(a) Quarantine tax on the \textsc{Ltc} backbone at matched mass $\phi$ (\sys\ minus the \textsc{Ltc} row), whole-sequence vs within-trajectory segment}} \\
\midrule
\quad $\phi{=}0.05$, whole-seq & $0.000{\pm}0.005$ & $0.000{\pm}0.000$ & $0.000{\pm}0.000$ & $0.001{\pm}0.000$ & $-0.000{\pm}0.000$ & $0.001{\pm}0.001$ & $7$K & \rev{$84$} & N/A \\
\quad $\phi{=}0.05$, segment & $0.001{\pm}0.002$ & $0.000{\pm}0.000$ & $0.000{\pm}0.000$ & $0.000{\pm}0.001$ & $-0.000{\pm}0.000$ & $0.001{\pm}0.000$ & $7$K & \rev{$81$} & N/A \\
\quad $\phi{=}0.20$, whole-seq & $-0.001{\pm}0.005$ & $0.001{\pm}0.000$ & $0.002{\pm}0.002$ & $0.002{\pm}0.002$ & $0.002{\pm}0.001$ & $0.002{\pm}0.001$ & $7$K & \rev{$83$} & N/A \\
\quad $\phi{=}0.20$, segment & $0.002{\pm}0.006$ & $-0.000{\pm}0.000$ & $-0.000{\pm}0.000$ & $0.001{\pm}0.003$ & $0.000{\pm}0.000$ & $0.007{\pm}0.001$ & $7$K & \rev{$80$} & N/A \\
\quad $\phi{=}0.40$, whole-seq & $-0.005{\pm}0.006$ & $0.002{\pm}0.000$ & $0.001{\pm}0.001$ & $0.003{\pm}0.004$ & $0.003{\pm}0.002$ & $0.012{\pm}0.002$ & $7$K & \rev{$80$} & N/A \\
\quad $\phi{=}0.40$, segment & $-0.005{\pm}0.018$ & $-0.000{\pm}0.000$ & $0.000{\pm}0.000$ & $0.008{\pm}0.004$ & $0.000{\pm}0.000$ & $0.008{\pm}0.001$ & $7$K & \rev{$81$} & N/A \\
\quad $\phi{=}0.80$, whole-seq & $-0.042{\pm}0.023$ & $0.009{\pm}0.002$ & $0.004{\pm}0.002$ & $0.019{\pm}0.007$ & $0.008{\pm}0.001$ & $0.045{\pm}0.005$ & $7$K & \rev{$82$} & N/A \\
\quad $\phi{=}0.80$, segment & $-0.046{\pm}0.028$ & $0.008{\pm}0.001$ & $0.001{\pm}0.000$ & $0.035{\pm}0.010$ & $0.002{\pm}0.002$ & $0.027{\pm}0.004$ & $7$K & \rev{$80$} & N/A \\
\midrule
\multicolumn{10}{l}{\text{(b) Fragmentation tax ($\phi{=}0.2$ split into $k$ pieces), retain $\Delta=0$ under deleting one block and a same-sample subset}} \\
\midrule
\quad $k{=}1$ pieces & $-0.002{\pm}0.006$ & $0.000{\pm}0.001$ & $0.000{\pm}0.000$ & $0.004{\pm}0.005$ & $0.001{\pm}0.000$ & $0.005{\pm}0.001$ & \rev{$8$K} & \rev{$88$} & N/A \\
\quad $k{=}2$ pieces & $0.004{\pm}0.013$ & $0.000{\pm}0.000$ & $-0.000{\pm}0.000$ & $0.004{\pm}0.003$ & $-0.000{\pm}0.000$ & $0.010{\pm}0.005$ & $8$K & \rev{$95$} & N/A \\
\quad $k{=}4$ pieces & $-0.001{\pm}0.006$ & $0.000{\pm}0.000$ & $0.000{\pm}0.000$ & $0.008{\pm}0.004$ & $0.000{\pm}0.000$ & $0.009{\pm}0.006$ & \rev{$10$K} & \rev{$102$} & N/A \\
\quad $k{=}8$ pieces & $0.000{\pm}0.006$ & $0.001{\pm}0.000$ & $0.000{\pm}0.000$ & $0.018{\pm}0.004$ & $0.000{\pm}0.000$ & $0.004{\pm}0.001$ & $12$K & \rev{$120$} & N/A \\
\bottomrule
\end{tabular}}
\tpnw{\textwidth}
\begin{tablenotes}[flushleft]
\scriptsize
\item[]  
The top block compares task utility with three discrete-time families. Continuous-time deletion times follow the eight-block, six-domain protocol of Table~\ref{tab:meth-all}, and N/A denotes unmeasured. Both taxes are \sys\ minus the matched \textsc{Ltc} reference.
\end{tablenotes}
\end{threeparttable}
\end{table*}

\smallskip\noindent\textbf{Backbone-width robustness.} On Human Activity, varying
$d_s\in\{32,64,96,128\}$ across \textsc{Ltc}, Neural-ODE, and \textsc{CfC} yields utility
taxes between \rev{$-0.0110$ and $+0.0200$}. Retain preservation remains exact
($\Delta=0$) at every tested width.

{\revon
\section{Multiple Deletable Units on One Trajectory}
\label{app:colocated}
We test Remark~\ref{rem:delscope} by placing $k\in\{2,4,8\}$ deletable units on one training
trajectory, together covering $15$--$30\%$ of its supervised steps, and deleting the earliest unit. The reference is a model
trained without that unit. It has the same backbone, and its surviving blocks are fitted from the
same seeds with the deleted unit's input zeroed. The $90$ configurations cover \textsc{Ltc}
on eight datasets, and \textsc{CfC} and Neural-ODE on Human Activity, each with three seeds. The
eight datasets are the six of \S\ref{sec:evaluation} together with Walker2d~\cite{todorov2012mujoco}
and the Intel Lab sensor readings~\cite{intellab2004}. Table~\ref{tab:colocated} reports the largest difference between
the post-deletion model and the reference. Under the per-block mask of Definition~\ref{def:split},
the surviving-block parameters and the outputs outside the deleted unit match the reference with a difference of exactly $0$
in all $90$ configurations. With unmasked block inputs the outputs differ by up to $0.25$.

In four of these cells we further replace the content of the deleted unit by $16$ different
candidates. The $16$ post-deletion models are identical under the mask, and their outputs spread by
up to $1.24$ without it. Averaged over seeds, assembling the post-deletion outputs takes $7$--$164\,\mu$s across configurations, against $8$--$218$\,s to refit
the surviving blocks when their inputs are unmasked. Backbone utility is identical in all $90$
configurations under both input rules, and block fit quality differs by at most $8\times10^{-6}$.
The isolation tax of Table~\ref{tab:segtax}, which is measured on the backbone, is therefore
unaffected by the mask.

\begin{table}[!htbp]\centering\revon
\caption{Deleting one of several units on one trajectory.}
\label{tab:colocated}
\begin{threeparttable}
\footnotesize\setlength{\tabcolsep}{2pt}
\begin{tabular*}{\columnwidth}{@{\extracolsep{\fill}}lcccccc}
\toprule
 & & & \multicolumn{2}{c}{\textbf{Masked}} & \multicolumn{2}{c}{\textbf{Unmasked}} \\
\cmidrule(lr){4-5}\cmidrule(lr){6-7}
\textbf{Backbone} & \textbf{Data} & \textbf{Runs} & $\Delta$param & $\Delta$out & $\Delta$param & $\Delta$out \\
\midrule
\textsc{Ltc} & $8$ & $72$ & $0$ & $0$ & $2.2\times10^{-4}$ & $6.9\times10^{-6}$ \\
\textsc{CfC} & $1$ & $9$ & $0$ & $0$ & $4.2\times10^{-3}$ & $3.9\times10^{-5}$ \\
Neural-ODE & $1$ & $9$ & $0$ & $0$ & $9.6\times10^{-2}$ & $2.5\times10^{-1}$ \\
\bottomrule
\end{tabular*}
\tpnw{\columnwidth}
\begin{tablenotes}[flushleft]
\scriptsize
\item[] \emph{Data} is the number of datasets and \emph{Runs} the number of configurations over $k\in\{2,4,8\}$ and three seeds. Entries are the largest absolute difference between the post-deletion model and a model trained without the deleted unit under masked and unmasked block inputs, for the surviving-block parameters ($\Delta$param) and the outputs outside the deleted unit ($\Delta$out).
\end{tablenotes}
\end{threeparttable}
\end{table}

\section{Multi-Step Projected Editing}
\label{app:projected}
\S\ref{sec:obstruction} analyzes local first-order edits, and Table~\ref{tab:meth-all} tests
single-step and heuristic retrospective baselines. We add a multi-step retrospective baseline.
Starting from an unconstrained \textsc{Ltc} trained on all data, it takes $200$ normalized gradient
steps on the forgetting objective and projects every step to produce no first-order change on a
sample of $2{,}112$ retained outputs. We run Human Activity, Lorenz, and Hopper with three seeds each
and three step sizes $\eta$. A run reaches retrain-level forgetting when its final forgetting score
is at least that of the retrained model.

At $\eta=0.03$ no run reaches retrain-level
forgetting (Table~\ref{tab:projected}). At $\eta=0.30$ every run does, but Human Activity accuracy drops by $0.06$--$0.08$,
forecasting error rises by up to $0.70$, and the forecasting runs overshoot the retrain-level
forgetting score by $4.5$--$18\times$. Only $\eta=0.10$ combines retrain-level forgetting with
preserved utility, and it does so in $4$ of $9$ runs. With $2{,}112$ constrained outputs, every projected run costs $13$--$46\times$ a retrain,
requires the retained data, and moves retained training outputs. Constraining $8{,}448$ outputs at
$\eta=0.10$, tested on four runs, keeps every retained training output within $0.07$. It also raises
the cost to $132$--$272\times$ a retrain and reduces the forgetting gain on Human Activity from
$0.14$--$0.35$ to $0.01$--$0.02$. \sys\ deletes exactly in microseconds, with $\Delta=0$ on every retained output
(\S\ref{sec:eval-exact}).

\begin{table}[!htbp]\centering\revon
\caption{Multi-step projected editing as a retrospective baseline.}
\label{tab:projected}
\begin{threeparttable}
\footnotesize\setlength{\tabcolsep}{4pt}
\begin{tabular*}{\columnwidth}{@{\extracolsep{\fill}}lcccc}
\toprule
\textbf{Method} & \textbf{Reached} & $\lvert\Delta\text{util}\rvert$ & \textbf{Max shift} & \textbf{Cost} \\
\midrule
Projected, $\eta=0.03$ & $0/9$ & $\le 0.001$ & $0.02$--$0.49$ & $14$--$44\times$ \\
Projected, $\eta=0.10$ & $4/9$ & $\le 0.003$ & $0.12$--$3.61$ & $13$--$44\times$ \\
Projected, $\eta=0.10$\tnote{$\dagger$} & $0/4$ & $\le 0.001$ & $0.01$--$0.07$ & $132$--$272\times$ \\
Projected, $\eta=0.30$ & $9/9$ & $\le 0.70$ & $14$--$148$ & $13$--$46\times$ \\
Retrain & reference & $\le 0.014$ & $1.9$--$6.2$ & $1\times$ \\
\bottomrule
\end{tabular*}
\tpnw{\columnwidth}
\begin{tablenotes}[flushleft]
\scriptsize
\item[] \textsc{Ltc} on Human Activity, Lorenz, and Hopper, three seeds each. \emph{Reached} counts runs with retrain-level forgetting. $\lvert\Delta\text{util}\rvert$ is the largest absolute change in validation accuracy or MSE, and \emph{Max shift} the largest change of a retained training output, both against the pre-deletion model. \emph{Cost} is relative to one retrain, which takes $223$--$363$\,s.
\item[$\dagger$] Constrains $8{,}448$ retained outputs, four runs.
\end{tablenotes}
\end{threeparttable}
\end{table}
}

\section{Adaptive, Architecture-Aware Membership Inference}
\label{app:adaptive}
Beyond the released-artifact threat model of \S\ref{sec:problem}, whose \rev{primary} adversary
is inference-only, we evaluate two construction-aware diagnostics,
release-engineering residue and within-trajectory boundary leakage, analyzed in
\S\ref{sec:eval-adaptive}. On the residue channel a naive checkpoint leaks
membership from slot existence (AUC $1.000$), whereas canonical release purges the
slot and all unit-specific material. Table~\ref{tab:adaptive} reports the
secondary per-cell boundary-leakage attack, \rev{whose post-deletion AUC equals that of the
deletion oracle (Definition~\ref{def:oracle}) in every cell.}
\begin{table}[!htbp]\centering
\caption{Within-trajectory boundary audit after deletion.}
\label{tab:adaptive}
\begin{threeparttable}
\footnotesize\setlength{\tabcolsep}{4pt}
\resizebox{\columnwidth}{!}{%
\begin{tabular}{l|ccc}
\toprule
\multicolumn{1}{c}{\textbf{Domain}} & \textbf{\textsc{Ltc}} & \textbf{Neural-ODE} & \textbf{\textsc{CfC}} \\
\midrule
Human Activity & \rev{$0.490$ {\scriptsize$[0.39,0.59]$}} & \rev{$0.479$ {\scriptsize$[0.39,0.58]$}} & \rev{$0.500$ {\scriptsize$[0.40,0.60]$}} \\
Hopper & \rev{$0.479$ {\scriptsize$[0.39,0.58]$}} & \rev{$0.417$ {\scriptsize$[0.32,0.51]$}} & \rev{$0.469$ {\scriptsize$[0.38,0.57]$}} \\
SWaT & \rev{$0.667$ {\scriptsize$[0.57,0.76]$}} & \rev{$0.656$ {\scriptsize$[0.56,0.75]$}} & \rev{$0.583$ {\scriptsize$[0.49,0.68]$}} \\
Lorenz & \rev{$0.521$ {\scriptsize$[0.43,0.62]$}} & \rev{$0.594$ {\scriptsize$[0.49,0.69]$}} & \rev{$0.583$ {\scriptsize$[0.48,0.68]$}} \\
Jena Climate & \rev{$0.521$ {\scriptsize$[0.43,0.62]$}} & \rev{$0.583$ {\scriptsize$[0.49,0.69]$}} & \rev{$0.604$ {\scriptsize$[0.51,0.70]$}} \\
S\&P 500 Sectors & \rev{$0.521$ {\scriptsize$[0.42,0.62]$}} & \rev{$0.448$ {\scriptsize$[0.34,0.55]$}} & \rev{$0.448$ {\scriptsize$[0.34,0.55]$}} \\
\bottomrule
\end{tabular}}
\tpnw{\columnwidth}
\begin{tablenotes}[flushleft]
\scriptsize
\item[]  \revon Entries are post-deletion AUCs of the white-box slow-state and output attack, pooled over three seeds ($96$ pairs), with pair-bootstrap $95\%$ confidence intervals. The attacked features are bit-identical to those of the deletion oracle (Definition~\ref{def:oracle}), and each entry is therefore also the oracle's AUC.
\end{tablenotes}
\end{threeparttable}
\end{table}

{\revon
\smallskip\noindent\textbf{Reconstruction with side information.} The white-box attacker of
\S\ref{sec:problem} is the label attack. It knows the architecture, the segment location, and the
inputs, and it reconstructs the secret label, or the secret target on a forecasting task. Two
variants change what the attacker knows about the segment. The input attack knows the label and
reconstructs the segment input, and the joint attack knows neither and reconstructs both on
classification. All three run gradient-based reconstruction on the released weights with $300$
optimization steps and $8$ restarts. We attack \textsc{Ltc} on
Human Activity and Lorenz with eight deletable units, four of which are deleted, over three seeds.

Table~\ref{tab:recon} compares the pre-deletion model, the post-deletion model, and a model whose
deleted blocks were never trained. The last two are identical, with an output difference of exactly
$0$ on the initial and final queries of every attack, and every attack returns the same reconstruction from both. The $0.48$
label accuracy of the second Human Activity seed therefore arises equally in a model that never
trained on the segment. After deletion with the masked backbone input, the input and joint attacks leave the segment input at its
random initialization, because the released outputs on the segment no longer depend on its input.
The two models remain identical when the attacker feeds the backbone the unmasked segment.

The pre-deletion column is a positive control, since that model lies outside the release model of
\S\ref{sec:problem}. On the pre-deletion model with the masked backbone input, the label attack recovers every label on
Human Activity and recovers the Lorenz target within an error of $0.08$. The input attack reaches a correlation of
$0.43$--$0.59$ with the true Human Activity segment. As a further check, we replace the input and the secret of the four
deleted segments and retrain the backbone from the same seed with the normalization statistics held fixed, once per dataset. The backbone's parameters and
its outputs on all training trajectories are unchanged, with a difference of exactly $0$.

\begin{table*}[!htbp]\centering\revon
\caption{Reconstruction by a white-box attacker.}
\label{tab:recon}
\begin{threeparttable}
\footnotesize\setlength{\tabcolsep}{4pt}
\begin{tabular*}{\textwidth}{@{\extracolsep{\fill}}llllccc}
\toprule
\textbf{Data} & \textbf{Attack} & \textbf{Metric} & \textbf{Backbone input} & \textbf{Before deletion} & \textbf{After deletion} & \textbf{Block never trained} \\
\midrule
Human Activity & Label & Label accuracy $\uparrow$ & Masked & $1.00$ / $1.00$ / $1.00$ & $0.00$ / $0.48$ / $0.00$ & $0.00$ / $0.48$ / $0.00$ \\
 & & & Unmasked & $1.00$ / $0.88$ / $0.75$ & $0.24$ / $0.12$ / $0.00$ & $0.24$ / $0.12$ / $0.00$ \\
 & Joint & Label accuracy $\uparrow$ & Masked & $0.29$ / $0.58$ / $0.29$ & $0.00$ / $0.48$ / $0.00$ & $0.00$ / $0.48$ / $0.00$ \\
 & & & Unmasked & $0.46$ / $0.42$ / $0.43$ & $0.16$ / $0.17$ / $0.09$ & $0.16$ / $0.17$ / $0.09$ \\
 & Joint & Input correlation $\uparrow$ & Masked & $-0.47$ / $-0.38$ / $-0.45$ & $-0.02$ / $0.02$ / $-0.02$ & $-0.02$ / $0.02$ / $-0.02$ \\
 & & & Unmasked & $0.05$ / $-0.03$ / $0.08$ & $0.03$ / $0.04$ / $0.08$ & $0.03$ / $0.04$ / $0.08$ \\
 & Input & Input correlation $\uparrow$ & Masked & $0.57$ / $0.43$ / $0.59$ & $0.03$ / $0.01$ / $0.03$ & $0.03$ / $0.01$ / $0.03$ \\
 & & & Unmasked & $0.09$ / $0.09$ / $0.07$ & $0.06$ / $0.07$ / $0.03$ & $0.06$ / $0.07$ / $0.03$ \\
\midrule
Lorenz & Label & Target error $\downarrow$ & Masked & $0.04$ / $0.07$ / $0.06$ & $44.5$ / $42.2$ / $43.2$ & $44.5$ / $42.2$ / $43.2$ \\
 & & & Unmasked & $0.50$ / $1.17$ / $0.61$ & $37.5$ / $34.9$ / $38.4$ & $37.5$ / $34.9$ / $38.4$ \\
 & Input & Input correlation $\uparrow$ & Masked & $0.44$ / $0.29$ / $0.09$ & $0.00$ / $-0.10$ / $0.18$ & $0.00$ / $-0.10$ / $0.18$ \\
 & & & Unmasked & $0.25$ / $-0.09$ / $-0.23$ & $-0.28$ / $-0.40$ / $-0.23$ & $-0.28$ / $-0.40$ / $-0.23$ \\
\bottomrule
\end{tabular*}
\tpnw{\textwidth}
\begin{tablenotes}[flushleft]
\scriptsize
\item[] Entries give the three seeds, and arrows point toward attacker success. \emph{Label accuracy} is the fraction of segment time steps at which the secret label is recovered, with chance at $0.18$. \emph{Target error} is the mean squared error of the recovered target. \emph{Input correlation} is the correlation between the reconstructed and the true segment input. In the \emph{Unmasked} rows the attacker feeds the backbone the unmasked segment.
\end{tablenotes}
\end{threeparttable}
\end{table*}
}

\section{Online Designation, Capacity, and Rebaseline}
\label{app:online}

\subsection{Formal Extension}

\smallskip\noindent\textbf{Three update paths.} Within a generation the backbone $\ths$ is fixed
and each segment is routed by deletion risk. Ordinary data trains $\ths$ (erasable only by
retraining), a risky segment trains only its slot $\thf^{(k)}$ (exactly $\bigoh(1)$-deletable),
and a deleted segment trains nothing. \rev{The deployment policy decides the route by data category at collection time. Categories with a
known retention or revocation policy, such as wearable records subject to consent withdrawal or
provisional sensor feeds, are routed to slots, and all other data follows the ordinary path.}
\rev{In forecasting with horizon $H$, a reading is also the training target of the cell $H$ steps earlier,
and a unit that covers a set of readings therefore starts $H$ steps before them.}

\begin{proposition}[Online slot deletion remains exact]
\label{prop:online}
Suppose a future segment is bound to a free slot $M_k$ before any of its information reaches
the slow backbone, and $M_k$ meets the keying, gradient-isolation, and no-readback assumptions
of Theorem~\ref{thm:exact}. Then deleting slot $k$ later is exact as in
Theorem~\ref{thm:exact}, with the oracle holding the quarantine pool fixed and the active set
reduced to $U_t\setminus\{k\}$.
\end{proposition}

\begin{proposition}[Necessity of pre-absorption isolation]
\label{prop:necessity}
Let $F_{\mathrm{ret}}(\tau;\ths)$ be the retain-output function, and assume output-keying, so
every retain cell outputs $F_{\mathrm{ret}}(\tau;\ths)$ independently of the removable
components $M_1,\dots,M_K$. A deletion rule removes a single $M_k$ without retraining $\ths$,
against a fixed oracle that retrains without the deleted unit (Definition~\ref{def:oracle}).
If a unit $u$ is exactly deletable, the deleted model matching the no-$u$ oracle on every
retain cell, then training on $u$ left the final retain-output function unchanged,
$F_{\mathrm{ret}}^{+u}=F_{\mathrm{ret}}^{-u}$ on the retain cells, weaker than parameter
equality $\ths^{+u}=\ths^{-u}$. If exact deletability must also preserve every other undeleted
unit, at most $K$ units are independently exactly deletable from one deployed model.
\end{proposition}

\subsection{Supplementary Evaluation}
\label{sec:eval-online}
Beyond a fixed editable set, \sys\ runs as a lifelong service on streaming data. It decides
editability when a segment first arrives and deletes, reclaims, and reuses slots at retain
$\Delta=0$ within each fixed-backbone generation. Rebaseline is an explicit retraining event
that may change retained outputs across generations, and subsequent deletions are exact against
the new backbone.

\smallskip\noindent\textbf{Online designation is exact and order-free.} A slot bound online, after
the backbone is frozen and the other slots are trained, deletes with no change to any retained
output or slow state ($\Delta\text{acc}=0$, $\lVert\Delta\hs\rVert=0$) and erases the bound secret
($1.00\to0.00$). The post-deletion model is bit-identical to pre-allocating the slot
($\max\lvert\Delta\text{logit}\rvert=0$), so the time of binding does not affect the result, the
empirical content of Proposition~\ref{prop:online}.

\smallskip\noindent\textbf{Bounded capacity and rebaseline.} When free slots become scarce, coarsening $c$
segments into one slot trades stored parameters ($5048\to631$) for coarser deletion, coupling the
$c$ co-located segments at retain $\Delta=0$. On Human Activity with \textsc{Ltc} (three-seed mean),
$c=1,2,4,8$ uses $8,4,2,1$ slots and $5048,2524,1262,631$ fast parameters, respectively.
Deleted-segment recall after removal is $0.00,0.00,0.00,0.04$, while survivor recall is
$1.00$, \rev{$0.87$, $0.82$} (not applicable when all eight segments share one slot), and
$\lVert\Delta\hs\rVert=0$ throughout. When the active pool fills, a
rebaseline commits one slot's data into the backbone and frees the slot, leaving backbone accuracy
unchanged across generations (\rev{$0.82$}) and the freed slot reusable and exactly deletable again
(Table~\ref{tab:rebaseline}).

\begin{table}[!htb]\centering
\caption{Rebaseline lifecycle.}
\label{tab:rebaseline}
\begin{threeparttable}
\scriptsize\setlength{\tabcolsep}{4pt}
\begin{tabular*}{\columnwidth}{@{\extracolsep{\fill}}lc}
\toprule
\textbf{Stage of the commit lifecycle} & \textbf{Measured} \\
\midrule
\multicolumn{2}{c}{\emph{Generation $g$ (backbone $\ths^{(g)}$ fixed, four active slots)}} \\
Foreground slot deletion & $\bigoh(1)$, retain $\Delta=0$ \\
\midrule
\multicolumn{2}{c}{\emph{Commit one slot by rebaseline to $g{+}1$}} \\
Cost, backbone retrain $+$ active-slot refit & \rev{$101 + 32$\,s} \\
\quad committed segment, recall with its slot freed & $0.33$ \\
\quad retain shift $g\!\to\!g{+}1$, $\max\lvert\Delta\text{logit}\rvert$ & \rev{$1.19$} \\
\midrule
\multicolumn{2}{c}{\emph{Generation $g{+}1$ (backbone $\ths^{(g+1)}$ fixed)}} \\
Active slot, recall on\,$\to$\,deleted & $1.00\!\to\!0.00$ \\
\quad retain change $\lVert\Delta\hs\rVert$ on that deletion & $0$ \\
Freed slot reused, new segment on\,$\to$\,deleted & \rev{$1.00\!\to\!0.01$} \\
\bottomrule
\end{tabular*}
\tpnw{\columnwidth}
\begin{tablenotes}[flushleft]
\scriptsize
\item[] \textsc{Ltc} on Human Activity, mean over three seeds. One active slot is committed from generation $g$ to $g{+}1$, and backbone validation accuracy is \rev{$0.82$} in both generations. Recall arrows show values before and after deletion.
\end{tablenotes}
\end{threeparttable}
\end{table}

{\revon
\smallskip\noindent\textbf{Scaling and amortized cost.} The $\bigoh(1)$ claim covers deletion
latency. Storage and block fitting grow linearly with the pool size
$K$, and the independent blocks can be fitted in parallel. We scale the pool on
Human Activity with \textsc{Ltc} (three-seed mean, Table~\ref{tab:scale}). Deletion stays at $3$--$6\,\mu$s with a retained
shift of $0$ up to $K=1024$, and query time depends only on the number of blocks active on the queried
trajectory.

We then replay $200$ delete-and-replace requests on a $32$-slot pool (Table~\ref{tab:stream}). Each
request deletes a random active slot and binds a new deletable segment to it. An ordinary segment
arrives alongside and is buffered, and every $32$ such arrivals trigger a rebaseline. \sys\ is charged
for every block fit and every rebaseline during the stream. Each baseline is charged one retrain per
request, with this cost measured over the first ten requests and extrapolated. Initial training is excluded for all
three methods. Over the $200$ requests \sys\ uses $67\%$ of the compute of SISA-CT and $27\%$ of full
retraining. Each \sys\ deletion takes microseconds, against $66$--$191$\,s per baseline deletion.

\begin{table}[!htbp]\centering\revon
\caption{Scaling the slot pool.}
\label{tab:scale}
\begin{threeparttable}
\footnotesize\setlength{\tabcolsep}{3pt}
\begin{tabular*}{\columnwidth}{@{\extracolsep{\fill}}rcccccc}
\toprule
$K$ & \textbf{Delete} & \textbf{Shift} & \textbf{Acc.} & \textbf{Storage} & \textbf{Query} & \textbf{Active} \\
\midrule
$8$ & $5.6\,\mu$s & $0$ & $0.763$ & $0.44\times$ & $2.0\times$ & $1$ \\
$32$ & $3.6\,\mu$s & $0$ & $0.763$ & $1.8\times$ & $2.0\times$ & $1$ \\
$64$ & $3.6\,\mu$s & $0$ & $0.763$ & $3.5\times$ & $2.0\times$ & $1$ \\
$128$ & $3.3\,\mu$s & $0$ & $0.760$ & $7.0\times$ & $2.0\times$ & $1$ \\
$256$ & $3.5\,\mu$s & $0$ & $0.754$ & $14\times$ & $2.9\times$ & $2$ \\
$512$ & $3.1\,\mu$s & $0$ & $0.749$ & $28\times$ & $4.8\times$ & $4$ \\
$1024$ & $3.0\,\mu$s & $0$ & $0.745$ & $56\times$ & $7.6\times$ & $7$ \\
\bottomrule
\end{tabular*}
\tpnw{\columnwidth}
\begin{tablenotes}[flushleft]
\scriptsize
\item[] \emph{Delete} is the time to zero the deleted block's parameters, averaged over $1{,}000$ repetitions, \emph{Shift} the change of retained outputs, and \emph{Acc.} the backbone validation accuracy. \emph{Storage} and \emph{Query} give block storage and per-step query time relative to the backbone alone, and \emph{Active} the number of blocks keyed to the queried trajectory.
\end{tablenotes}
\end{threeparttable}
\end{table}

\begin{table}[!htbp]\centering\revon
\caption{Cumulative compute over a stream of delete-and-replace requests.}
\label{tab:stream}
\begin{threeparttable}
\footnotesize\setlength{\tabcolsep}{4pt}
\begin{tabular*}{\columnwidth}{@{\extracolsep{\fill}}rccc}
\toprule
\textbf{Requests} & \textbf{\sys} & \textbf{SISA-CT} & \textbf{Full retrain} \\
\midrule
$10$ & $216$\,s ($0$) & $682$\,s & $1{,}726$\,s \\
$50$ & $1{,}894$\,s ($1$) & $3{,}408$\,s & $8{,}631$\,s \\
$200$ & $9{,}174$\,s ($6$) & $13{,}632$\,s & $34{,}523$\,s \\
\bottomrule
\end{tabular*}
\tpnw{\columnwidth}
\begin{tablenotes}[flushleft]
\scriptsize
\item[] \textsc{Ltc} on Human Activity, $32$-slot pool, three-seed mean. Parentheses give the number of rebaselines included in the \sys\ total.
\end{tablenotes}
\end{threeparttable}
\end{table}
}

\section{Generality and Grid Invariance}
\label{sec:eval-generality}
Exactness and the constant-time cost are properties of the backbone, which leaves the
keyed isolation module as an \rev{open} design point. The recurrent fast block used throughout
can be swapped for a static keyed adapter, a small MLP read-off over $[\hs;x]$ of the
parameter-efficient form that discrete isolation methods favor, and both memorize the
planted secret comparably and delete at exactly $\Delta=0$ on every canary and
integration grid (Appendix~\ref{app:flex}). An existing adapter-based or
parameter-efficient isolation module therefore attaches to the backbone unchanged and inherits the
same exact, constant-time deletion (Remark~\ref{rem:flexible}).

\smallskip\noindent\textbf{Continuous-time integrity.}\label{sec:eval-grid} The
deletion target is a continuous interval rather than a fixed grid of discrete
steps, which the following experiment tests directly. We delete the same continuous interval of a trajectory while
refining the explicit-Euler integration, increasing the number of substeps from $3$
to $6$ to $12$. The canary-forgetting score remains $0.981$--$0.982$ for \textsc{Ltc},
\rev{$0.993$--$0.998$} for Neural-ODE, and $0.998$ for \textsc{CfC}. The retained outputs
change by exactly zero at every step size, and the canary is memorized before and
forgotten after at every step size (the closed-form \textsc{CfC} is grid-invariant
by construction). The deletable unit is the
continuous interval at any integration step size, so the guarantee is a property of the
continuous-time model.

\section{Online Service Algorithm}
\label{app:service}

Algorithm~\ref{alg:cisu} in the main text gives the core training-and-deletion
procedure. Algorithm~\ref{alg:gen} gives the online extension with bounded
editable capacity. A deployed instance maintains a fixed-generation backbone
$\ths^{(g)}$, an active slot pool, and a commit buffer $\mathcal{D}$, thereby
separating immediately deletable content from data that can be safely absorbed
into a later generation. A deletion-risky segment binds to a free slot, while an
ordinary segment is buffered for the next generation. When the active pool
becomes nearly full, the buffer becomes large, or a scheduled window elapses,
rebaseline trains a new backbone on the buffered and committed data, refits the
still-active slots against the new backbone state, and switches generations
atomically. This preserves constant-time deletion for active risky segments.

\begin{algorithm}[!htbp]
\small
\caption{Generation-based \sys\ service loop.}
\label{alg:gen}

\begin{algorithmic}[1]
\Statex \textbf{state} generation $g$, fixed backbone $\ths^{(g)}$, active pool $U\subseteq\{1,\dots,K\}$, commit buffer $\mathcal{D}$
\Statex \textbf{on arriving segment $u$}
\If{$u$ is deletion-risky \textbf{and} $|U|<K$}
  \State $k\gets$ a free slot; train $\thf^{(k)}$ on $u$ against the fixed $\ths^{(g)}$; $U\gets U\cup\{k\}$
\Else
  \State append $u$ to $\mathcal{D}$
  \State \Comment{\textcolor{teal}{ordinary data, buffered for the next generation}}
\EndIf
\Statex \textbf{on delete request for slot $k$}
\State $\thf^{(k)}\gets 0$;\quad $U\gets U\setminus\{k\}$ \Comment{\textcolor{teal}{$\bigoh(1)$, retain unchanged}}
\Statex \textbf{on rebaseline trigger} ($|U|$ near $K$, $\mathcal{D}$ large, or window elapsed)
\State train $\ths^{(g+1)}$ on $\mathcal{D}\cup\{\text{committed}\}$; refit $\thf^{(k)}$ for risky $k\in U$; switch $g\gets g{+}1$ atomically
\end{algorithmic}
\end{algorithm}

\balance
\section{Proofs}
\label{app:proofs}

\begin{proof}[Proof of Proposition~\ref{prop:equiv}]
Stack the retained outputs as $F_\retain(\theta)$, so each retained output's
first-order change under $\Delta\theta$ is the corresponding row of $J_\retain$,
that is, $\mathrm{d}F_\retain[\Delta\theta]=J_\retain\Delta\theta$. This vanishes for
every retained output if and only if $\Delta\theta\in\ker J_\retain=\Rspan^{\perp}$.
A retain-preserving forget edit is a $\Delta\theta$ with $J_\retain\Delta\theta=0$
and $\gu^{\top}\Delta\theta\neq0$, which exists if and only if $\gu$ has a nonzero
component in $\Rspan^{\perp}$, that is, $\gu\notin\Rspan$.
\end{proof}

\begin{proof}[Proof of Lemma~\ref{lem:floor}]
Split $\Delta\theta=\Delta_\parallel+\Delta_\perp$ with
$\Delta_\parallel=P_\retain\Delta\theta$ in the retain row space and
$\Delta_\perp\in\ker J_\retain$. Then $J_\retain\Delta_\perp=0$, so
$\norm{J_\retain\Delta\theta}=\norm{J_\retain\Delta_\parallel}\ge
\sigma_{+}\norm{\Delta_\parallel}$, the last step because $\Delta_\parallel$ lies
in the row space, on which every singular value is at least $\sigma_{+}$. Writing
$g_{\mathrm{t}}=g_\parallel+g_\perp$ with
$\norm{g_\parallel}=\sqrt{1-\rho_\perp^{2}}\,\norm{g_{\mathrm{t}}}$ and
$\norm{g_\perp}=\rho_\perp\norm{g_{\mathrm{t}}}$, and using
$\norm{\Delta_\perp}\le B$,
\begin{align*}
\mu &\le \langle g_{\mathrm{t}},\Delta\theta\rangle \\
&=\langle g_\parallel,\Delta_\parallel\rangle
  +\langle g_\perp,\Delta_\perp\rangle \\
&\le\norm{g_\parallel}\norm{\Delta_\parallel}
  +\rho_\perp\norm{g_{\mathrm{t}}}B,
\end{align*}
so $\norm{\Delta_\parallel}\ge
(\mu-\rho_\perp\norm{g_{\mathrm{t}}}B)/\norm{g_\parallel}$ whenever the
numerator is positive, which gives~\eqref{eq:floor}.
\end{proof}

\begin{proof}[Proof of Lemma~\ref{lem:state}]
The slow state solves the initial-value problem $\dot{\hs}=\fs(\hs,x_s)$,
$\hs(0)=\hs^{0}$, whose right-hand side contains neither $\hf$ nor $\thf$. By
existence and uniqueness, $\hs(t)$ is determined by $(\ths,x_s)$, and differentiating
with respect to $\thf$ gives $\partial\hs(t)/\partial\thf=0$.
\end{proof}

\begin{proof}[Proof of Lemma~\ref{lem:grad}]
In the computational graph, $\ths$ reaches the deletable content through three
paths, (i) the slow readout $\rs$ on the deletable cells, (ii) the fast block via
the dependence of $\ff$ on $\hs$, and (iii) the slow flow that integrates the
deletable-unit input and feeds a later retain output. Detaching the slow readout
removes path (i), passing $\hs.\mathrm{detach}()$ into $\ff$ removes path (ii), and
the quarantined input $x_s$, which is zero on deletable cells, removes path (iii)
because the slow state and its gradient with respect to $\ths$ never depend on the
deletable-unit input. With all three paths absent, $\ths$ is updated by the retain
loss on a slow trajectory independent of the editable content, so it equals the
backbone produced by the same retain-only Stage-1 training problem.
\end{proof}

\begin{proof}[Proof of Lemma~\ref{lem:confine}]
Differentiate~\eqref{eq:full-output} with respect to $\thf^{(k)}$. The term
$\rs(\hs(t))$ vanishes by Lemma~\ref{lem:state}, and the terms for $j\neq k$ vanish
because distinct fast blocks share no parameters and, being self-contained, read no
other block's state. The surviving term is
$\delmask_k(t)\,\partial\rf(\hf^{(k)}(t))/\partial\thf^{(k)}$, which is zero
whenever $\delmask_k(t)=0$.
\end{proof}

\begin{proof}[Proof of Theorem~\ref{thm:exact}]
The backbone $\ths$ is trained only on retain cells (Lemma~\ref{lem:grad}) and is
frozen before any fast block is trained, so it is identical with or without
$u_k$. For $j\neq k$, block $\thf^{(j)}$ is trained on its own segment against the
frozen $\ths$. \rev{Its input $x^{(j)}$ masks $u_k$'s interval (Definition~\ref{def:split}), and
its training problem is therefore the same with and without $u_k$'s content.} By
Lemma~\ref{lem:confine} and the block-triangular split, it is
independent of $\thf^{(k)}$, and is therefore unchanged. Removing block $k$ sets
its contribution $\delmask_k\,\rf(\hf^{(k)})$ in~\eqref{eq:full-output} to zero,
which is exactly the deletion oracle for $u_k$ (Definition~\ref{def:oracle}), the
same quarantined backbone $\mathcal{A}(U)$ run with editable set
$U\setminus\{u_k\}$. The two models agree at every cell.
\end{proof}

\begin{proof}[Proof of Corollary~\ref{cor:cost}]
By Theorem~\ref{thm:exact} the oracle is reproduced without recomputing $\ths$ or
any surviving $\thf^{(j)}$. Direct indexing finds $\thf^{(k)}$ without scanning the
other slots, and purging or zeroing its $P_f$ stored parameters gives the stated bound.
\end{proof}

\begin{proof}[Proof of Proposition~\ref{prop:ddp}]
Because $\fs$ does not depend on $\hf$ in~\eqref{eq:blocktri}, the slow field at
the deleted and undeleted states differs only through $\hs$, which gives the
closed system~\eqref{eq:errsys}. Its right-hand side is locally Lipschitz in
$e_s$ and vanishes at $e_s=0$, so $e_s\equiv0$ is its unique solution from
$e_s(0)=0$. Deleting block $k$ leaves $\ths$, the slow state $\hs$ (since
$e_s\equiv0$), and every other fast block $\thf^{(j)},\hf^{(j)}$ with $j\neq k$
unchanged. On a retained cell the gate $\delmask_k$ is zero, so block $k$
contributes nothing there, while the slow term and the surviving blocks $j\neq k$
are unchanged, so every retained output is unchanged.
\end{proof}

\begin{proof}[Proof of Proposition~\ref{prop:metric}]
The retain-safe set $\ker J_\retain$ and the pairing $\gu^{\top}\Delta\theta$ are
defined without reference to a metric. Reweighting by $M$ changes the
steepest-ascent direction $M^{-1}\gu$ but neither $\ker J_\retain$ nor the pairing,
so the existence condition $\gu\notin\Rspan$ is unchanged. A local metric therefore
alters optimizer behavior while leaving the first-order obstruction unchanged.
\end{proof}

\begin{proof}[Proof of Proposition~\ref{prop:modulus}]
For each $t\in[t_a,t_b]$ choose a net time $s_{j(t)}$ with
$|t-s_{j(t)}|\le\delta$. Then
$(I-P_\retain)\gamma(t)^{\top}\ell'(t)=(I-P_\retain)
(\gamma(t)^{\top}-\gamma(s_{j(t)})^{\top})\ell'(t)$, whose norm is at most
$L\delta\norm{\ell'(t)}$. Applying $I-P_\retain$ to~\eqref{eq:forget-identity}
and the triangle inequality gives
$\norm{(I-P_\retain)\gu}\le\int_{t_a}^{t_b}\norm{\ell'(t)}\,L\delta\,dt
=L\delta\,\norm{\ell'}_{1}$, with
$\norm{\ell'}_{1}=\int_{t_a}^{t_b}\norm{\ell'(t)}\,dt$.
\end{proof}

\begin{proof}[Proof of Corollary~\ref{cor:ct-floor}]
Proposition~\ref{prop:modulus} gives $\rho_\perp(\gu)\le\bar\rho$. The
Lemma~\ref{lem:floor} bound is nonincreasing in $\rho_\perp$ on the feasible regime
$\norm{\gu}B\ge\mu$, which holds here since
$\mu\le\langle\gu,\Delta\theta\rangle\le
\norm{\gu}\norm{\Delta\theta}\le\norm{\gu}B$.
Substituting $\rho_\perp\le\bar\rho$ and
$\bar\rho\norm{\gu}=L\delta\norm{\ell'}_{1}$ into~\eqref{eq:floor}
gives~\eqref{eq:ct-floor}.
\end{proof}

\begin{proof}[Proof of Proposition~\ref{prop:grid}]
Each result depends on the structural facts that $\fs$ ignores $(\hf,\thf)$, that
distinct fast blocks are self-contained, and that $\delmask_k$ selects a continuous
interval. A structure-preserving integrator evaluates the slow update through a
computation that never reads the fast state and each surviving block's update
through a computation that reads no other block, so the facts hold at every step,
the arithmetic of every surviving block is identical before and after deletion, and
the gradients in Lemmas~\ref{lem:state}--\ref{lem:confine} remain zero at any
$\Delta t$. When step selection or error control reads the joint state, deleting a
block can change the accepted steps, and for a consistent, stable scheme only
convergence of the discrepancy survives. The experiment in
\S\ref{sec:eval-grid} confirms fixed-step invariance.
\end{proof}

\begin{proof}[Proof of Proposition~\ref{prop:online}]
By the input quarantine and detachments of Lemma~\ref{lem:grad}, the backbone
receives no gradient from the bound segment, so $\hs$ and $\ths$ are identical
with or without slot $k$. The segment is confined to slot $k$
(Lemma~\ref{lem:confine}), gated to its own cells by $\delmask_k$, so removing the
slot leaves the backbone, slow state, and every surviving slot unchanged
(Proposition~\ref{prop:ddp}), and every retained output with it. The argument uses
only that binding precedes backbone absorption, so it holds for online-assigned
slots.
\end{proof}

\begin{proof}[Proof of Proposition~\ref{prop:necessity}]
By output-keying the deployed retain outputs equal $F_{\mathrm{ret}}^{+u}$, and
removing $M_k$ leaves the retain path unchanged, so the deleted model still outputs
$F_{\mathrm{ret}}^{+u}$ on retain cells. Exactness forces
$F_{\mathrm{ret}}^{+u}=F_{\mathrm{ret}}^{-u}$ there, an equality that holds at the
function level alone. For the bound, deleting $u$ must also preserve every other
undeleted unit, so the assignment of independently deletable units to components
is injective, giving at most $K$.
\end{proof}

\section{Further Cost Analysis}
\label{app:complexity}
\rev{We use the notation of \S\ref{sec:complexity}.} In \eqref{eq:traincost}, the fast-block term stays below the backbone term when
$E_2d_f^2N_E<E_1d_s^2(1-\phi)N$. Our experiments use $d_f=16$ and
$d_s\in\{64,96\}$, in the modest-$\phi$ regime where the measured isolation tax
stays within noise (Table~\ref{tab:segtax}).

\emph{Inference} adds the keyed term $\sum_k\delmask_k\rf(\hf^{(k)})$ to the readout. \rev{Only the $m_t$ blocks keyed to the queried trajectory run, giving a per-step cost $\bigoh(d_s^2 + m_t d_f^2)$. Table~\ref{tab:scale} reports the measured query times.}

\emph{Memory and capacity} scale with the editable interface. One fast block per
unit gives relative parameter overhead $Kp_f/p_s$, and \rev{fast-block} fitting time grows linearly
with $K$ ($5$, $9$, $19$, and \rev{$36$}\,s for $K=1,2,4,8$, \rev{with the totals in
Table~\ref{tab:segtax}}). Increasing the editable fraction also reduces the data
available to the backbone. The $\phi$-sweep in Table~\ref{tab:segtax}
characterizes the resulting utility boundary.

\end{document}